\pdfoutput=1
\documentclass[letterpaper,twocolumn,10pt]{article}

\usepackage{usenix2019_v3}
\usepackage{amsmath}
\usepackage{amssymb}
\usepackage{booktabs}
\usepackage{multirow}
\usepackage{pifont}
\usepackage{placeins}
\usepackage{xspace}
\usepackage{array}
\usepackage{enumitem}
\usepackage{tikz}
\usepackage[scaled=0.88]{zi4}
\usepackage[most]{tcolorbox}
\usepackage{listings}
\usepackage[capitalise,noabbrev]{cleveref}
\crefformat{section}{\S#2#1#3}
\Crefformat{section}{\S#2#1#3}
\crefformat{subsection}{\S#2#1#3}
\Crefformat{subsection}{\S#2#1#3}
\crefrangeformat{section}{\S\S#3#1#4--#5#2#6}
\Crefrangeformat{section}{\S\S#3#1#4--#5#2#6}
\crefrangeformat{subsection}{\S\S#3#1#4--#5#2#6}
\Crefrangeformat{subsection}{\S\S#3#1#4--#5#2#6}
\crefmultiformat{section}{\S\S#2#1#3}{ and~#2#1#3}{, #2#1#3}{, and~#2#1#3}
\Crefmultiformat{section}{\S\S#2#1#3}{ and~#2#1#3}{, #2#1#3}{, and~#2#1#3}
\crefmultiformat{subsection}{\S\S#2#1#3}{ and~#2#1#3}{, #2#1#3}{, and~#2#1#3}
\Crefmultiformat{subsection}{\S\S#2#1#3}{ and~#2#1#3}{, #2#1#3}{, and~#2#1#3}

\hypersetup{
  pdfpagemode=UseNone,
  pdfstartview={FitH},
  pdfview={FitH},
  pdfpagelayout={OneColumn}
}

\definecolor{codebg}{HTML}{FAF8F4}
\definecolor{codeborder}{HTML}{DFD9CE}
\definecolor{codeaccent}{HTML}{2563B8}
\definecolor{codekw}{HTML}{2563B8}
\definecolor{codestr}{HTML}{189E6E}
\definecolor{codeapi}{HTML}{C8740E}
\definecolor{codeedit}{HTML}{D4483B}
\definecolor{codecomment}{HTML}{8C8375}
\definecolor{codeink}{HTML}{3F3A33}
\definecolor{codenum}{HTML}{948C7E}

\newtcolorbox{codebox}{
  enhanced,
  colback=codebg,
  colframe=codeborder,
  boxrule=0.45pt,
  borderline west={2.2pt}{0pt}{codeaccent},
  arc=2.5pt,
  outer arc=2.5pt,
  left=4pt,
  right=5pt,
  top=4pt,
  bottom=4pt,
  boxsep=1pt
}

\makeatletter
\renewcommand{\paragraph}{\@startsection{paragraph}{4}{\z@}{1.25ex \@plus 0.4ex \@minus 0.2ex}{-0.5em}{\normalfont\normalsize\bfseries}}
\makeatother

\AtBeginDocument{\setlength{\emergencystretch}{2em}}
\setlist[itemize,1]{leftmargin=1.25em,label=\textbullet,itemsep=3pt,topsep=4pt,parsep=0pt,partopsep=0pt}
\setlist[itemize,2]{leftmargin=1.25em,label=--,itemsep=1.5pt,topsep=2pt,parsep=0pt,partopsep=0pt}
\setlist[enumerate,1]{leftmargin=1.4em,itemsep=2pt,topsep=3pt,parsep=0pt,partopsep=0pt}

\DeclareRobustCommand{\cstep}[1]{\tikz[baseline=(char.base)]{\node[shape=circle,fill=white,draw=black!75,line width=0.52pt,inner sep=0.55pt,minimum size=7.3pt,text=black!90,font=\sffamily\bfseries\fontsize{5.8}{5.8}\selectfont] (char) {#1};}}

\newcommand{\sys}{NNceptor\xspace} %
\newcommand{\nnbench}{NNbench\xspace}
\newcommand{\vllm}{vLLM\xspace}
\newcommand{\sglang}{SGLang\xspace}
\newcommand{\nnsight}{NNsight\xspace}
\newcommand{\ndif}{NDIF\xspace}

\newcommand{\interpengine}{interp-engine\xspace}
\newcommand{\pyvene}{pyvene\xspace}
\newcommand{\vllmlens}{vLLM-Lens\xspace}
\newcommand{\vllmhook}{vLLM-Hook\xspace}

\newcommand{\transformerlens}{TransformerLens\xspace}
\newcommand{\dmilib}{DMI-Lib\xspace}
\newcommand{\origami}{OrigaMI\xspace}
\newcommand{\mia}{MIA\xspace}
\newcommand{\tp}{TP\xspace}
\newcommand{\ep}{EP\xspace}
\newcommand{\pp}{PP\xspace}

\newcommand{\sae}{SAE\xspace}

\definecolor{suppGreen}{HTML}{188038}
\definecolor{suppAmber}{HTML}{C8740E}
\definecolor{suppRed}{HTML}{C5221F}
\newcommand{\cmark}{\textcolor{suppGreen}{\ding{51}}}
\newcommand{\pmark}{\textcolor{suppAmber}{\textbf{\textasciitilde}}}
\newcommand{\xmark}{\textcolor{suppRed}{\ding{55}}}

\makeatletter
\def\@maketitle{\newpage
 \vspace*{-0.5em}
 \begin{center}%
  {\Large\bf \@title \par}%
  \vskip 0.6em
  {\large\it
   \lineskip .3em
   \begin{tabular}[t]{c}\@author
   \end{tabular}\par}%
 \end{center}%
 \par
 \vskip 0.4em
}
\makeatother

\begin{document}

\date{}

\title{\Large \bf White-Box Model Serving at Scale}

\author{
{\rm Zikai Wang{\hypersetup{hidelinks}\thanks{Equal contribution.}}}\quad
{\rm Jaden Fiotto-Kaufman\footnotemark[1]}\quad
{\rm Adam Belfki}\quad
{\rm Emma Bortz}\quad
{\rm Cheng Tan}\quad
{\rm David Bau}\\[0.25em]
Northeastern University
}

\maketitle

\begin{abstract}
Language models are powerful yet opaque.
White-box methods for interpretability, safety monitoring, and activation
steering open this black box by inspecting and modifying internal activations
during inference.
These methods need to scale to frontier models with hundreds of billions of parameters.
However, production serving engines such as \vllm and \sglang struggle to support
such white-box methods because they assume that
no client observes or alters the forward pass.
White-box interventions instead break this assumption by requiring per-request control
flow and accessible internal tensors, forcing existing tools either to freeze predefined operations
at startup or to fall back to global eager execution.

We present \sys, a white-box model serving system that runs dynamic, per-request Python
interventions while preserving the scalability and performance of production serving.
To achieve this,
\sys combines two core techniques:
\emph{execution virtualization} runs each request's program as a coroutine over its own batch rows,
coalescing calls across requests and hiding GPU sharding;
and \emph{on-demand state materialization}
reconstructs only queried internal slices from compact boundary states that kernels already write
while splitting CUDA graphs only at declared hook \emph{taps}, keeping fused kernels and compiled
graph spans intact.

Plugged into unmodified \vllm across models up to 405B parameters,
\sys retains 87--98\% of native throughput for live Python interventions at compiled tap sites
and 34--78\% in eager mode at undeclared sites, delivering up to $9.2\times$ higher offline throughput
and $>9\times$ higher sustainable online load over existing dynamic serving systems.
\end{abstract}

\section{Introduction}
\label{sec:intro}

Can an LLM inference system support white-box access to model internals without sacrificing
scalability? Large language models have gained much of their power by scaling general-purpose
learning over input-to-output objectives~\cite{sutton2019bitter}, so the traditional approach to
production is to deploy ``black-box'' models that provide no access to model internals. However, as
frontier models increasingly solve complex tasks without verbalizing their reasoning in
chain-of-thought outputs, the efficacy of traditional black-box oversight is
degrading~\cite{taylor2026monitorability,lindsey2026priorities}. Frontier labs and safety auditors
are therefore bringing \emph{white-box} methods from exploratory science into pre-release auditing
and live production
monitoring~\cite{anthropic2025sonnet45,aisi2025whitebox,nanda2025pragmatic,dooms2026kimi,lindsey2026priorities}.
In these systems, practitioners decode internal activations to catch unverbalized
misalignment~\cite{kramar2026building,openai2026detecting,lindsey2026priorities}, localize behaviors
on attention heads and neurons~\cite{meng2022locating,ameisen2025circuit,lindsey2026priorities},
and steer or ablate states in flight~\cite{turner2023steering,lu2026assistant}.

We investigate how to enable white-box services at scale in production serving engines such as
\vllm~\cite{kwon2023efficient} and \sglang~\cite{zheng2024sglang} on large open-weight
models~\cite{grattafiori2024llama,deepseekai2024deepseekv2,qwen2026qwen35} across three
regimes. In \emph{interactive research servers}~\cite{fiottokaufman2025nnsight}, researchers and
autonomous agents iteratively test thousands of ad-hoc interventions over prompt batches on hosted
models~\cite{shaham2024multimodal,tigges2026neurons}. In \emph{offline batch sweeps}, practitioners
harvest activations, score features, or patch circuits across million-token
corpora~\cite{conmy2023towards,anderson2026interpretability,gao2025scaling}. In \emph{live production deployments},
registered probes and steering policies execute across decode steps within tight latency budgets
while preserving compiled serving throughput~\cite{kramar2026building,cunningham2026constitutional,dooms2026kimi,lee2025cast}.

\begin{figure*}[t]
\centering
\includegraphics[width=\textwidth]{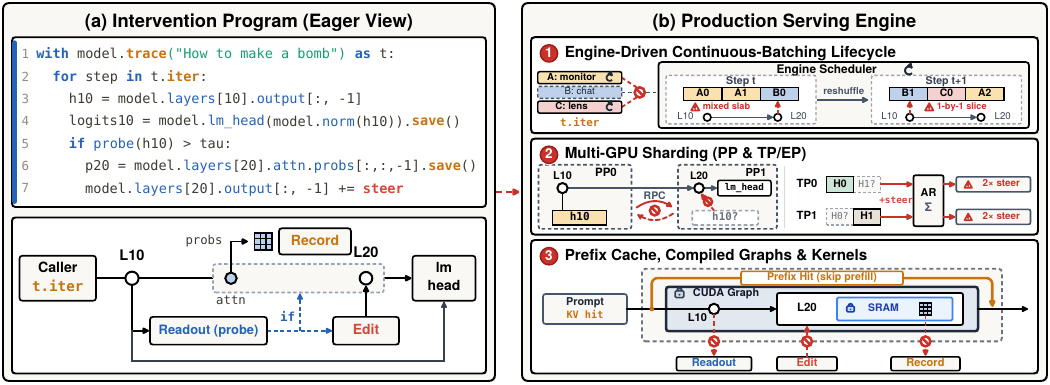}
\vspace{-7pt}
\caption{(a)~A runtime safety monitor in \nnsight~\cite{fiottokaufman2025nnsight}: on each decode
step (\texttt{t.iter}), it decodes layer~10 (\texttt{h10}) via \texttt{lm\_head}~\cite{nostalgebraist2020interpreting}
and scores a harm \texttt{probe}~\cite{cunningham2026constitutional} to conditionally log layer~20
attention (\texttt{p20}) and steer generation (\texttt{+= steer})~\cite{lee2025cast}. (b)~Direct
execution on a serving engine fails across \cstep{1}~scheduler-driven continuous batching over
reshuffled flat buffers, \cstep{2}~pipeline stages (\pp, mid-step RPC deadlock) and sharded ranks
(\tp, partial reads and $2\times$\texttt{steer} across \texttt{AR}), and \cstep{3}~skipped cached
prefixes, static CUDA graphs, and SRAM-fused kernels.}
\label{fig:example}
\vspace{-5pt}
\end{figure*}

Each regime requires executing stateful logic \emph{inside} the forward pass, as in the safety
monitor of \Cref{fig:example}a. On each decode step (\texttt{t.iter}), the program reads layer~10's
hidden state (\texttt{h10}), projects it through \texttt{lm\_head} to inspect early token
predictions, and scores it with a linear \texttt{probe} to detect harmful intent. When triggered
(\texttt{if probe(h10) > tau}), it logs layer~20's attention weights (\texttt{p20}) to audit
attended context and adds a vector (\texttt{+= steer}) to redirect generation toward refusal.
Running such logic post hoc outside the engine is impractical because dumping full model
activations and attention matrices spans gigabytes of transient GPU memory per request and causal
edits (\texttt{+= steer}) must modify state before downstream layers consume it. Moreover, because white-box methods iterate
rapidly~\cite{nanda2025pragmatic,lindsey2026priorities,tigges2026neurons}, practitioners
continually submit new programs and update policies over shared multi-GPU models that take minutes
to load, requiring one live engine to host heterogeneous programs without
restarts~\cite{nnbench2026}.

Supporting this capability is hard because today's serving engines rely on two assumptions that
hold only for black-box generation.

First, \emph{execution is the same for all requests}: every request runs the
same forward pass and differs only in its tensor values.
The engine therefore can \emph{share} execution across
requests, packing them into scheduler-driven batches~\cite{yu2022orca,kwon2023efficient} (\cstep{1} in \Cref{fig:example}b)
and partitioning computation across GPUs~\cite{shoeybi2019megatron,lepikhin2021gshard,narayanan2021efficient},
as a fixed sequence of collective operations in lockstep for every request (\cstep{2}).

Second, \emph{clients do not read intermediate data}: they observe only the generated tokens.
The engine therefore \emph{elides} internal state and dispatch (\cstep{3}),
keeping intermediates inside fused kernels~\cite{dao2022flashattention,dao2024transformers,yang2025gated},
capturing layers into static graphs~\cite{nvidia2026cudagraphs},
and skipping recomputation of cached prompt prefixes~\cite{kwon2023efficient,zheng2024sglang}.

White-box interventions, however, break both assumptions.
Each request carries its own intervention program that targets different sites,
applies different computations, and branches on its own intermediate values, so requests no longer
share one control flow. These programs also exist precisely to read, and often edit, the intermediate
states that the engine elides. Existing serving-engine tools~\cite{nnbench2026} resolve this tension
globally by giving up one side. Ahead-of-time plugins and compiled
DSLs~\cite{xu2026easysteer,lin2026interpengine,fang2026mia,blum2026origami} keep engine speed for
pre-known tasks by compiling fixed operations and custom kernels before serving starts, but cannot
run new programs live. Dynamic wrappers~\cite{cooney2026vllmlens} run arbitrary Python hooks at
request time via global eager execution.

We aim to build an inference system that supports dynamic white-box access without giving up
serving performance.

Two complementary observations about white-box workloads make this possible.
First, although requests vary in per-request control flow, they still \emph{share the physical
forward pass} and layer progression, allowing the runtime to synchronize and re-batch heterogeneous
programs at module boundaries.
Second, each program touches only selected sites and tensor slices on its own batch rows, while
optimized execution retains module boundaries and compact boundary states to reconstruct only those
slices without global deoptimization.

Based on these observations, we present \sys
(\Cref{sec:overview}), a white-box serving system that keeps physical serving execution intact and
exposes a single-request view via \emph{execution virtualization} and \emph{on-demand state
materialization}:

\begin{itemize}

\item \textbf{Execution virtualization (\Cref{sec:virtualization}).}

    White-box requests vary in per-request control flow, yet still share one physical forward pass that the engine batches and partitions for performance and scalability.
    \sys reconciles the two by stepping each request's coroutine ahead over its own batch rows
    until its next module access, turning module boundaries into dynamic rendezvous points that
    coalesce shared calls or vectorize templates (\Cref{sec:virt-coroutines}) and coordinate sharded
    and pipelined modules across GPUs (\Cref{sec:virt-distributed}).

\item \textbf{On-demand state materialization (\Cref{sec:optimizations}).}
  White-box programs read the states engines elide, and eager fallback sacrifices speed.
  \sys instead keeps fused kernels intact and preserves compiled graph spans around queried state:
  it reconstructs queried tensor slices from compact boundary states that kernels already write
  (\Cref{sec:opt-fusion}), isolates shared prefix caches by policy salt, and splits CUDA graphs only
  at pre-declared hook sites (\emph{taps}) so callers can freely submit and update Python programs
  at those sites without restarts, falling back to eager dynamic mode for undeclared sites
  (\Cref{sec:opt-runtime}).

\item \textbf{Implementation and evaluation at scale (\Cref{sec:impl,sec:evaluation}).} Plugged
  into unmodified \vllm, \sys spans dense models up to 405B and hybrid MoE/recurrent kernels on
  \nnbench~\cite{nnbench2026}. At $B=256$, \sys retains 94--98\% of native throughput at 70B and
  87--95\% at 405B-FP8 at compiled tap sites, and 34--78\% in eager mode at undeclared sites on 70B;
  overall, \sys delivers up to $9.2\times$ higher offline throughput and $>9\times$ higher
  sustainable online load than dynamic wrappers, and $2.7\times$--$2.8\times$ faster 32K
  kernel-slice inspection than prior serving tools.
\end{itemize}

\section{Background and Motivation}
\label{sec:background}

\subsection{Intervention Workloads and Programs}
\label{sec:bg-workloads}

Standard LLM serving treats a model as an opaque token-to-token function whose internal activations
exist only transiently in reused GPU buffers or on-chip SRAM. White-box methods instead inspect and
modify these states during execution to study computation, monitor unsafe behavior, or steer
generation. Following \nnbench~\cite{nnbench2026}, forward interventions compose three
primitives:\footnote{A fourth primitive, backward \emph{gradients} for
output sensitivity~\cite{kramar2024atp,ameisen2025circuit}, requires autograd tapes and saved
forward activations that inference frameworks and serving kernels omit~\cite{paszke2019pytorch,kwon2023efficient,nnbench2026}.}
\begin{itemize}
\item \textbf{Readouts.} Run an auxiliary forward operator on a layer's hidden state to decode
  what information the model has computed so far. For example, a logit
  lens~\cite{nostalgebraist2020interpreting} applies the model's final output head to an
  intermediate layer to see how next-token predictions evolve across depth, while linear
  probes~\cite{belinkov2022probing,goldowskydill2025detecting} and sparse autoencoders
  (\sae{}s)~\cite{huben2024sparse} project hidden states to detect safety-relevant behaviors or
  isolate interpretable features.
\item \textbf{Edits.} Modify activations in flight either to control model behavior or to locate
  which components cause an output. Activation
  steering~\cite{turner2023steering,rimsky2024steering} adds a direction vector during the forward
  pass or across decoding steps to push generation toward a target behavior such as refusal,
  whereas activation patching and
  ablation~\cite{vig2020investigating,meng2022locating,wang2023interpretability} overwrite or zero
  out specific layers or attention heads across runs to test whether the prediction changes.
\item \textbf{Recording.} Stream raw hidden states or attention probabilities across layers and
  prompts from GPU memory to host storage to build activation datasets for training probes and
  \sae{}s offline~\cite{lieberum2024gemma,gao2025scaling} or audit trajectories.
\end{itemize}

Practical workloads compose these primitives across layers and decode steps (\texttt{t.iter} in
\Cref{fig:example}a)~\cite{cunningham2026constitutional,lee2025cast,nostalgebraist2020interpreting}.
Because white-box science and safety have no settled operator set, practitioners combine custom
PyTorch math, model submodules (\texttt{lm\_head}), and stateful control flow beyond any fixed
plugin catalog without knowing batch co-scheduling, multi-GPU topology, or kernel layouts ahead of
time, motivating general Python programs over an isolated single-request view.

\subsection{Why Shared Serving Execution Conflicts with White-Box Programs}
\label{sec:bg-collisions}

Executing such logical single-request programs directly via forward hooks on a production serving
engine~\cite{kwon2023efficient,vllm2025v1,zheng2024sglang} fails across three runtime layers
(\cstep{1}--\cstep{3} in \Cref{fig:example}b).

\paragraph{Engine-driven scheduling and dynamic batching.}
In a serving engine (\cstep{1} in \Cref{fig:example}b), GPU execution runs inside isolated worker
processes driven by an asynchronous iteration-level scheduler~\cite{yu2022orca,kwon2023efficient}.
As requests enter, advance, and finish across steps, continuous batching
packs variable-length prefill and decode tokens from concurrent requests (\texttt{A}, \texttt{B},
\texttt{C}) into a single shared $[N_{\text{tok}}, d]$ activation buffer whose layout shifts across
steps (\texttt{Step t} to \texttt{Step t+1}). Consequently, a caller's per-step generation loop
(\texttt{t.iter}) cannot step the model directly, and raw module hooks receive a reshuffled
shared batch buffer instead of one request's sequence. Even when hooks slice out
individual requests, stepping Python logic and auxiliary calls (\texttt{lm\_head}, \texttt{probe})
one request at a time serializes host dispatch across the batch and fragments GPU execution into
per-request kernel launches.

\paragraph{Multi-GPU model sharding.}
To host large models across GPUs, serving engines partition layers and weights across distributed
workers (\cstep{2} in \Cref{fig:example}b). Under pipeline parallelism
(\pp)~\cite{narayanan2021efficient}, layer~10 runs on \texttt{PP0} while layer~20 and the output head
run on \texttt{PP1}: \texttt{PP1} lacks the local activation \texttt{h10} needed to gate steering at
layer~20, while synchronous cross-stage RPCs from \texttt{PP0} to invoke \texttt{PP1}'s output head
mid-step deadlock against the forward pipeline. Under tensor and expert parallelism (\tp,
\ep)~\cite{shoeybi2019megatron,lepikhin2021gshard,deepseekai2026deepseekv4}, intra-layer
projections, routed experts, and the output head are partitioned across lockstep SPMD ranks
(\texttt{TP0}, \texttt{TP1}), leaving each rank with only a feature slice or, on deferred-reduction
projections and MoE blocks, an unreduced partial sum. Naive per-rank hooks therefore read incomplete
shards (\texttt{H0?}), double-count additive edits ($2\times$\texttt{steer}) across trailing
all-reduces, or deadlock collectives when conditional branches evaluated on rank-local shards
diverge across ranks.

\paragraph{Prefix caching, compiled graphs, and unmaterialized kernel states.}
Finally, serving engines seal execution behind three nested runtime optimizations (\cstep{3} in
\Cref{fig:example}b). Across requests, prefix caching skips prefill computation on cached prompt
blocks, bypassing hooks and handing prefill readouts a truncated suffix tensor while allowing one
request's edits to pollute shared KV blocks read by co-scheduled requests. Across layers,
static CUDA graphs~\cite{nvidia2026cudagraphs} replay captured forward spans over fixed HBM buffers
without Python dispatch, blocking hooks inside captured regions. Within individual layers, custom
C++ and Triton kernels avoid HBM materialization: FlashAttention and
PagedAttention~\cite{dao2022flashattention,dao2024flashattention,kwon2023efficient} keep attention
probabilities (\texttt{attn.probs}) in on-chip SRAM over scattered KV pages, while chunked
recurrent~\cite{dao2024transformers,yang2025gated} and fused MoE kernels keep per-token states and
unscaled expert outputs internal. Neither global eager mode, which disables CUDA graphs and stalls fast GPUs on per-layer Python
dispatch, nor eager PyTorch attention, which lacks paged equivalents and alters reduction order, is
viable.

\paragraph{Limits of existing serving-engine tools.}
Existing serving-engine tools~\cite{nnbench2026} specialize opposite ends of this trade-off.
\emph{Engine forks and ahead-of-time plugins}, including bespoke \vllm/\sglang
patches~\cite{anderson2026interpretability,dooms2026kimi,xu2026easysteer,blum2026origami},
\interpengine~\cite{lin2026interpengine}, \vllmhook~v1/\mia~\cite{ko2026vllm,fang2026mia},
\dmilib~\cite{yu2026enabling}, and steering
plugins~\cite{transformerlens2026drivers,hotwire2026vllm}, wire fixed operators, static buffers, or
custom kernels into the forward graph before serving starts; while fast on pre-known tasks, source
forks drift from evolving upstream engines and static graphs cannot execute new Python programs on a
live server. Conversely, \emph{dynamic hook wrappers} such as \vllmlens~\cite{cooney2026vllmlens}
run late-bound Python callbacks across workers by forcing global eager execution, bypassing prefix
caches, and recomputing attention off-kernel.

\section{System Overview}
\label{sec:overview}

\begin{figure}[t]
\centering
\includegraphics[width=\columnwidth]{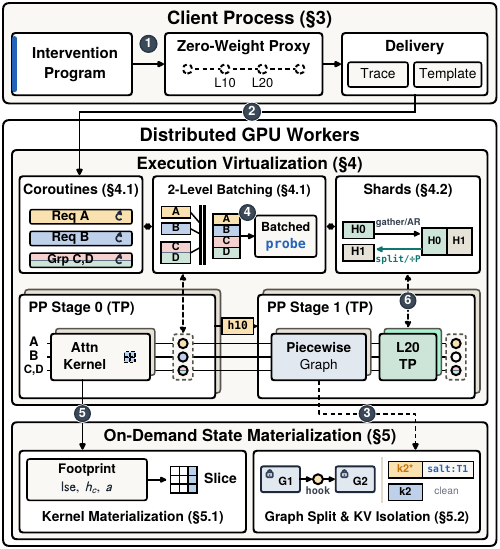}
\vspace{-6pt}
\caption{Architecture and execution flow of \sys: \cstep{1}~zero-weight proxy,
\cstep{2}~trace/template delivery, \cstep{3}~piecewise graph taps and salted KV caches,
\cstep{4}~coroutines and two-level batching, \cstep{5}~slice recovery, and
\cstep{6}~shard/stage virtualization.}
\label{fig:architecture}
\vspace{-5pt}
\end{figure}

To resolve the conflicts in \Cref{sec:bg-collisions}, \sys decouples a logical single-request
intervention program from physical batched, sharded, and compiled execution (\Cref{fig:architecture}).

\paragraph{Client-side model proxy and intervention delivery.}
In a serving deployment, the client process holds no model weights. Building on the deferred
tracing interface of \nnsight and \ndif~\cite{fiottokaufman2025nnsight}, \sys exposes a lightweight
\emph{zero-weight model proxy} on the client (\cstep{1} in \Cref{fig:architecture}) that mirrors the
loaded architecture without allocating GPU memory. Expressing Python programs against this logical
model keeps callers independent of batch composition, parallel sharding, and kernel layouts, leaving
shared resource coordination to the worker runtime. \sys delivers captured blocks to workers
(\cstep{2}) either as \emph{per-request traces} for ad-hoc runs or as \emph{runtime-registered
templates} installed and cleared on the fly without engine restarts across incoming traffic or named
requests.

\paragraph{Execution contract and scope.}
Over read-only model weights and deterministic interventions, \sys provides a bounded
single-request abstraction with three guarantees. First, \emph{read semantics} expose each
request's unsharded activations and supported virtual kernel slices (\Cref{tab:kernel-sites})
within documented numerical tolerances without altering forward outputs. Second, \emph{write
semantics} propagate in-flight edits at supported boundaries to downstream layers and subsequent
decode steps of that request. Third, \emph{non-interference} ensures that one request's
intervention does not alter co-scheduled requests' outputs or cached KV blocks. Hooks visit sites in forward layer order across distributed ranks and recomputation, with unsupported
variants returning unavailable markers.

\paragraph{Worker execution lifecycle.}
Inside each GPU worker, \sys interposes between the model runner and model modules without forking
the engine. \sys salts prefix-cache hashes at request submission and splits CUDA graphs at startup
only at declared hook taps (\cstep{3}), replaying compiled segments at runtime while keeping taps
open to live traces and templates. As the forward pass advances, active interventions step on the
worker thread at module boundaries (\cstep{4}, \Cref{sec:virtualization}), materializing queried
intra-kernel slices (\cstep{5}, \Cref{sec:optimizations}) and resolving distributed shards and
cross-stage dependencies on the fly (\cstep{6}), while unhooked layers and co-scheduled requests
stay on the engine's native fast path.

\section{Execution Virtualization}
\label{sec:virtualization}

Arbitrary Python interventions cannot be statically analyzed to predict which modules or stages they
will touch next. By stepping each coroutine ahead until it suspends on its next module access, \sys
turns hooked module boundaries into dynamic rendezvous points that reveal every request's next stop
on the fly, re-batching independent GPU calls (\Cref{sec:virt-coroutines}) while issuing
single-collective shard assemblies and skipping unnecessary pipeline waits
(\Cref{sec:virt-distributed}).

\subsection{Coroutines and Two-Level Batching}
\label{sec:virt-coroutines}

\begin{figure}[t]
\centering
\includegraphics[width=\columnwidth]{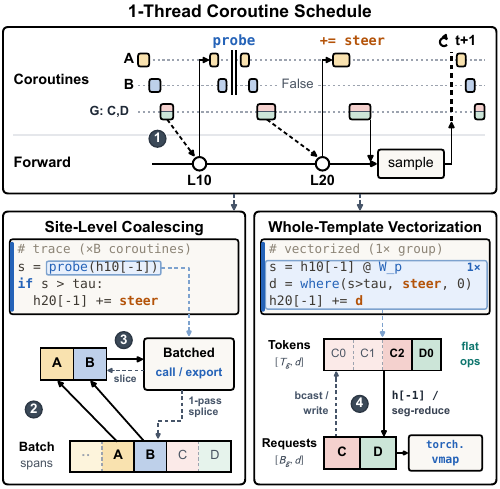}
\vspace{-6pt}
\caption{Run-ahead coroutine lifecycle and two-level batching (\Cref{sec:virt-coroutines}):
\cstep{1}~coroutines and template groups step on one thread to park at next hooks;
\cstep{2}~narrowed spans feed \cstep{3}~barrier-coalesced calls and exports, while
\cstep{4}~vectorized templates lower across packed token and per-request layouts.}
\label{fig:virt-coroutines}
\vspace{-5pt}
\end{figure}

To keep single-request Python semantics at batch speed, \sys layers two levels of batching over
run-ahead coroutines (\Cref{fig:virt-coroutines}): always-on \emph{site-level coalescing} at shared
module calls, and \emph{whole-template vectorization} at the request level when concurrent requests
share a straight-line template.

\paragraph{Forward-pass clock and span projection.}
\sys runs each active request's intervention as a cooperative coroutine on the worker's forward
thread (\Cref{fig:virt-coroutines}, top), interposing lightweight module proxies (\emph{envoys})
linked to a central \emph{interleaver}. Before a step begins, newly arrived coroutines (\texttt{A},
\texttt{B}, and group \texttt{G: C,D}) run ahead sequentially until each blocks on its first
requested site \texttt{L10}, registering its pending read or write and parking (\cstep{1}), while
continuing decode coroutines remain parked from the prior step. Because active coroutines run ahead
to their next target site before the model advances, \emph{each module boundary forms a deterministic
synchronization point across the batch}, while unhooked modules pass straight through via an $O(1)$
lookup. When the forward pass reaches a hooked site, the interleaver resumes waiting coroutines on
the same thread until each parks at a downstream layer (\texttt{A} and \texttt{G} at \texttt{L20},
while \texttt{B} exits the branch) or at the next step gate \texttt{t+1}.

At each step, \emph{each scheduled request occupies one contiguous token span $[s_i, s_i + n_i)$} in
the flat $[N_{\text{tok}}, d]$ activation buffer (\texttt{Batch spans} in
\Cref{fig:virt-coroutines}), with multi-step chunked prefill disabled (\Cref{sec:conclusion}) so
each prompt completes in one step. Before resuming request~$i$ on a read, \sys's \emph{batcher} narrows a per-visit copy of the buffer
to rows $[s_i, s_i + n_i)$ (\cstep{2}) and writes edits back on exit. Request-local indexing and
in-place edits thus apply strictly to request~$i$'s slice while leaving unhooked tokens intact and
protecting saved slices from downstream in-place kernels.

\paragraph{Site-level coalescing across isolated coroutines.}
Even when co-scheduled requests run distinct Python or branch on \texttt{if probe(h10) > tau}, they
often share submodules like \texttt{model.norm} and \texttt{lm\_head}, probes or \sae{}s, edits,
and exports at the same layer (\Cref{fig:virt-coroutines}, bottom left).
Running them per coroutine reloads weights, launches small kernels, and copies buffers $B$ times.
\sys merges them dynamically without static analysis because the forward-pass clock aligns waiting
coroutines at each boundary and merged operations never mix data across requests: eligible calls
are \emph{row-independent}, like norms, unembeddings, linear probes, and \sae{}s depending only on
each input row, or \emph{span-bounded}, like attention-pooling and exponentially weighted
probes~\cite{mckenzie2025detecting,kramar2026building,cunningham2026constitutional} over
$[s_i, s_i + n_i)$; edits and exports touch disjoint spans.

Keeping inline Python isolated per coroutine so untaken branches skip downstream work, \sys
coordinates each boundary through a \emph{site-level barrier}.
When coroutines \texttt{A} and \texttt{B} call an eligible module like \texttt{probe} at
\texttt{L10}, each yields to the barrier.
Once waiting coroutines yield or park downstream, \sys groups matching calls, packs inputs via a
zero-copy view or \texttt{[A|B]} concatenation at \cstep{2}, runs one batched kernel at \cstep{3}
with span lengths $n_i$ for span-bounded operators, and slices results back; chained calls like
\texttt{lm\_head(model.norm(h10))} coalesce across rounds.
Asynchronous exports reuse this barrier at \cstep{3}, merging yielded spans into one background
transfer per layer per step and returning offset handles.
Likewise, while coroutines pause before the next layer runs, \sys buffers slice edits and splices
them with unedited spans in one concatenation pass on exit, avoiding $B$ full-buffer copies.

\paragraph{Whole-template vectorization.}
Coalescing merges shared calls and exports across heterogeneous Python, yet stepping $B$ coroutines
across $K$ sites still pays $O(B \cdot K)$ switches and inline PyTorch dispatches like
\texttt{h10[-1] @ W\_p}, \texttt{argmax}, and norm-rescaled steering that stall decode steps.
For a shared straight-line template, \sys lifts merging one level earlier to the \emph{entire
template}, collapsing $B_g$ requests at step start into one \emph{group coroutine} per step to cut
host dispatch from $O(B \cdot K)$ to $O(K)$.
This is sound because such templates run identical tensor operations per request, using
\texttt{torch.where} for predication and saved lists for cross-step outputs, where every value has
one row per token or one slot per request.

Prefill-only templates bind only to first-step requests, whereas multi-step templates group prefill
and decode together despite ragged spans, like prefill \texttt{C} with three tokens and decode
\texttt{D} with one in \Cref{fig:virt-coroutines}, exposing each request's step index as a
per-request tensor so decode-only edits can be predicated with \texttt{torch.where}.
Each step, \sys binds scheduled matching requests without padding and lifts values onto two unpadded
layouts.
\emph{Packed token tensors} $[T_g, d]$, shown as \texttt{[C0|C1|C2|D0]}, hold group rows via a
zero-copy view when contiguous in $[N_{\text{tok}}, d]$ or GPU gather and scatter when interleaved;
pointwise operations, constant projections, non-token reductions, and token-wise calls or exports
run flat on $[T_g, d]$ in one kernel.
\emph{Per-request tensors} $[B_g, d]$, shown as \texttt{[C|D]}, hold one slot per request; at
\cstep{4}, boundary indexing via \texttt{h[0]} or \texttt{h[-1]} and \texttt{float32} segment
reductions like \texttt{sum}, \texttt{mean}, \texttt{amax}, and \texttt{amin} map
$[T_g, d] \to [B_g, d]$, where operations lower via \texttt{torch.vmap} and broadcast back over
each request's span when combined with token tensors.
Group coroutines share the forward-pass clock and site barrier with ad-hoc ones so shared calls
still coalesce across both levels, while templates with host branches or cross-step state fall back
at registration to coalesced per-request execution (Appendix~A).

\subsection{Distributed Shard and Stage Virtualization}
\label{sec:virt-distributed}

\begin{figure}[t]
\centering
\includegraphics[width=\columnwidth]{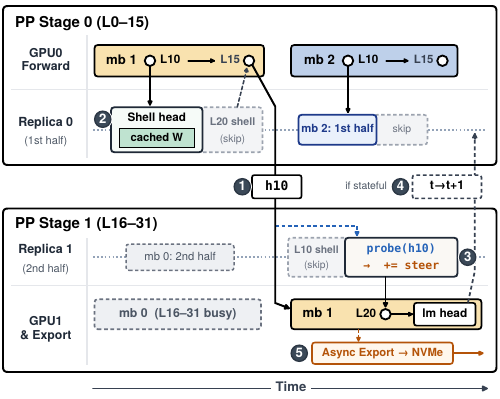}
\vspace{-6pt}
\caption{Pipeline-parallel timeline across mirrored coroutine replicas and module shells
(\Cref{sec:virt-distributed}): \cstep{1}~in-band forward slice transfer, \cstep{2}~local
state-shipped shell calls, \cstep{3}~stage-local writes over non-local shells, \cstep{4}~selective
cross-step return, and \cstep{5}~stage-local async export.}
\label{fig:virt-distributed}
\vspace{-5pt}
\end{figure}

Distributed serving partitions model state spatially within layers (\tp, \ep) and temporally across
pipeline stages (\pp). Because the forward-pass clock aligns active coroutines at each layer
boundary, \sys coordinates distributed state once per batch at module and stage boundaries without
per-request collectives or cross-stage write RPCs.

\paragraph{Module-boundary shard assembly under \tp and \ep.}
At hooked intra-layer modules, the interleaver assembles and re-splits rank-local shards in a
single collective per batch outside the batcher's per-request narrowing, leaving unhooked modules
free of extra collectives. Symmetric entry and exit rules match each module's partitioning. Feature-sharded
outputs such as column-parallel projections all-gather the full feature axis on entry (reordering
packed QKV heads into logical layout) and slice each rank's partition back on exit. Deferred
partial-sum outputs, including row-parallel projections and MoE combine layers, all-reduce the sum
on entry and scale by $1/P$ across the $P$ ranks on exit so the block's trailing all-reduce
preserves the exact edit magnitude. Out-of-order calls to sharded modules such as \texttt{lm\_head}
similarly coalesce across coroutines at the site barrier before running one lockstep matrix
multiplication and all-gather.

\paragraph{Stage-aligned coroutine execution under \pp.}
Across pipeline stages (\Cref{fig:virt-distributed}), \sys runs deterministic replicas of the full
intervention coroutine (\texttt{Replica~0} and \texttt{Replica~1}) over lightweight placeholder shells for
non-local layers, serving local modules and relaying read slices so every stage evaluates identical
Python branches and state. \emph{Aligning replicas
with the pipeline schedule lets forward cross-stage reads ride in-band on existing microbatch
transfers and applies downstream writes locally on the owning stage.} When a coroutine reads
\texttt{h10} on stage~0 for downstream use, stage~0 snapshots the slice and packs it into \vllm's
inter-stage tensor dictionary with microbatch \texttt{mb\,1} at the \texttt{L15}--\texttt{L16}
boundary (\cstep{1}); stage~1's replica receives \texttt{h10} at \texttt{L10 shell}, evaluates the
same \texttt{probe(h10)} branch, and applies \texttt{+= steer} directly at \texttt{L20} while stage~0's
write to \texttt{L20 shell} is a local no-op (\cstep{3}). Because run-ahead coroutines park directly at their next
requested site without static code analysis, each upstream stage knows at step end whether any
coroutine awaits a later stage's output; stages with no downstream wait skip post-sampling
synchronization so stage~0 immediately pipelines \texttt{mb\,2} alongside stage~1's \texttt{mb\,1},
while stateful traces awaiting late-stage outputs receive them point-to-point across steps
(\texttt{t}$\to$\texttt{t+1}, \cstep{4}). Two mechanisms handle operations that depart from forward stage order.
For \emph{out-of-order calls via background parameter shipping (\cstep{2})}, when stage~0 invokes
stage~1's normalization or \texttt{lm\_head} while paused at \texttt{L10}, stage~1's forward thread
is busy executing \texttt{mb\,0} (or blocked in inter-stage receive); a background listener on the
owning stage serves read-only module parameters over an out-of-band control link (pre-fetching
shared heads such as \texttt{lm\_head} at load time) so stage~0 executes \texttt{Shell head} locally
without RPC deadlock.
For \emph{stage-local export elision (\cstep{5})}, export-only reads such as bulk harvesting do not
enter downstream computations on other stages, so non-owning stages deterministically return the
shared export handle without queueing inter-stage transfers while only the owning stage streams out
the tensor locally.

\section{On-Demand State Materialization}
\label{sec:optimizations}

\subsection{Materializing Intra-Kernel States}
\label{sec:opt-fusion}

\begin{figure}[t]
\centering
\includegraphics[width=\columnwidth]{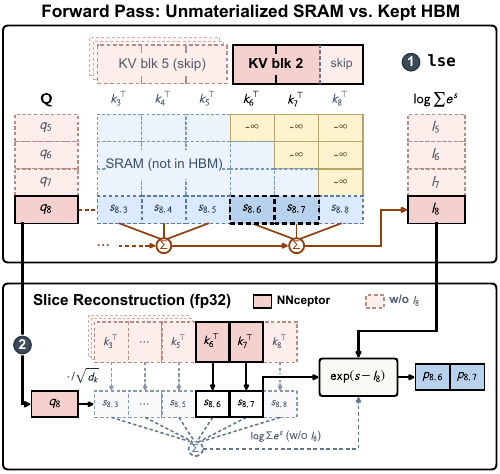}
\vspace{-6pt}
\caption{On-demand slice materialization over paged FlashAttention (\Cref{sec:opt-fusion}):
\cstep{1}~retaining per-row \texttt{lse} from the untouched forward kernel enables
\cstep{2}~\texttt{float32} slice recovery from only queried $q$ and referenced KV pages
(\texttt{KV blk 2}), skipping unqueried pages (\texttt{KV blk 5}).}
\label{fig:opt-materialization}
\vspace{-5pt}
\end{figure}

\paragraph{Contract-driven interface-to-kernel mapping.}
Fused serving kernels compute intermediate tensors in registers or SRAM without writing them to HBM.
\sys virtualizes these states through a two-sided structural contract (\Cref{tab:kernel-sites}).
On the caller side, interventions query a finite set of named, algebraically defined sites with
declared logical axes rather than arbitrary temporaries.
On the engine side, serving engines dispatch through a known catalog of production kernels that
already expose compact HBM boundary states across their existing interfaces, such as per-row
\texttt{lse} normalizers, chunk-boundary state caches, and inter-stage MoE workspaces.
Because both the site algebra and kernel catalog are known a priori, \sys binds each registered
kernel to a declarative \emph{site reader} implementing the exact interface-to-kernel mapping and
distributed axis layout.
Each reader checks kernel flags explicitly, returning an unavailable marker on unsupported options
like sliding windows, softcaps, or quantized KV caches, and tags every slice with its provenance as
a direct export, exact reconstruction, or intra-chunk derivation.
Running production kernels untouched preserves exact forward trajectories and tracks upstream
kernels without custom forks.

\begin{table}[t]
\centering
\footnotesize
\setlength{\tabcolsep}{3.5pt}
\renewcommand{\arraystretch}{1.15}
\begin{tabular}{@{}
  >{\raggedright\arraybackslash}p{0.22\columnwidth}
  >{\raggedright\arraybackslash}p{0.28\columnwidth}
  >{\raggedright\arraybackslash}p{0.44\columnwidth}
@{}}
\toprule
\textbf{Kernel Family} & \textbf{Logical Site Interface} & \textbf{Kernel Export \& Slice Contract} \\
\midrule
Tiled attention \newline {\scriptsize (FlashAttn, MLA)} &
\texttt{lse}, \texttt{scores}, \texttt{probs} \newline
{\scriptsize (\texttt{query}, \texttt{heads}, \texttt{key})} &
Retain per-row \texttt{lse} on untouched forward launch; gather queried KV pages or MLA latents via block table and reconstruct \texttt{float32} $P = \exp(S - \text{lse})$. \\
\addlinespace[2pt]
Chunked recurrent \newline {\scriptsize (GDN, KDA~\cite{kimiteam2025linear}, Mamba-2)} &
\texttt{chunk\_states}, \texttt{states} \newline
{\scriptsize (\texttt{chunks}/\texttt{tokens}, \texttt{heads})} &
Capture chunk-boundary states or decode cache; serve boundaries directly and advance touched chunks in \texttt{float32} to interior tokens. \\
\addlinespace[2pt]
Fused MoE \newline {\scriptsize (unquant.\ Triton GEMM)} &
\texttt{expert\_input}, \newline
\texttt{expert\_activation}, \newline
\texttt{expert\_output} \newline
{\scriptsize (\texttt{tokens}, \texttt{slot}/\texttt{expert})} &
Snapshot inter-stage workspace before reuse; index queried token-expert pairs directly and project only queried rows. \\
\bottomrule
\end{tabular}
\vspace{-4pt}
\caption{Interface-to-kernel contract mapping logical sites onto boundary states from untouched serving kernels.}
\label{tab:kernel-sites}
\vspace{-5pt}
\end{table}

\paragraph{Lazy shim interposition and coordinate-bounded recovery.}
At runtime, a lightweight shim intercepts each registered kernel entry point, invoking the
underlying kernel directly at zero overhead when no coroutine awaits a virtual site.
When a coroutine parks on a site like \texttt{attn.probs} (\Cref{fig:example}a), the shim enables
boundary-state retention on the untouched launch at \cstep{1} in \Cref{fig:opt-materialization} and
hands the lazy site reader to the interleaver.
On slicing, the reader narrows to request~$i$'s span $[s_i, s_i + n_i)$ and materializes only the
queried coordinates in \texttt{float32} at \cstep{2}, gathering only referenced KV blocks via the
block table and applying the corresponding bounded slice rules in \Cref{tab:kernel-sites} for
recurrent chunks and MoE pairs.
Operating over each kernel's native boundary interface extends the same attention sites to MLA
across both expanded prefill and absorbed latent decode, where off-kernel query and key hooks fail.
Under \tp or \ep, each rank reconstructs only its local slices per the reader's declared axis
layout before one sum all-reduce; virtual kernel sites remain read-only while causal edits act at
module or head outputs (\Cref{sec:conclusion}).

\subsection{Graph Taps and Prefix-Cache Isolation}
\label{sec:opt-runtime}

\paragraph{Segment-boundary taps in piecewise CUDA graphs.}
When $K$ candidate hook sites (\emph{taps}, spanning module, intra-module, or kernel boundaries)
across a $D$-layer model are declared at startup, \sys uses piecewise CUDA-graph
capture~\cite{vllm2025v1,nvidia2026cudagraphs} to cut host round-trips from $O(D)$ eager launches
to $O(K)$ while replaying intervening spans as captured segments (\Cref{fig:architecture}, bottom
right). Unlike static plugins that bake fixed operators into the graph, taps record generic
interleaver handoffs so callers can submit traces, attach probes, and register or clear templates
across any tap subset on the fly without restarts or recapture. Because captured segments replay
over static buffers padded to $N_{\text{pad}} \ge N_{\text{tok}}$ rows and ignore return values,
each tap trims padding on entry to $[0, N_{\text{tok}})$ and copies edits back \emph{in place} on
exit, while per-visit copies protect saved slices before the next step overwrites the buffer.
Without taps, workers run in \emph{dynamic} eager mode for ad-hoc sites with continuous batching,
sharding, and slice recovery.

\paragraph{Prefix-cache isolation and scope.}
Because serving engines key prefix-cache blocks only by prompt tokens, sharing blocks across
interventions risks skipping prefill hooks or letting edits pollute co-scheduled KV caches.
Above unmodified \vllm, \sys enforces isolation via per-request \emph{cache salts} mixed into the
root block hash (\Cref{fig:architecture}, bottom right): unhooked traffic keeps its native
namespace, deterministic templates reading uncached suffixes with uniform token-wise writes, like
suffix monitors or all-token steering, share a registration-hashed salt, and ad-hoc traces,
full-prefix readouts, or position-dependent edits fall back to unique salts and private prefill.
Extending reuse to those general cases requires upstream block-manager support: disposable private
KV pages for isolated prefill edits, and block-hash-keyed snapshots co-evicted with \vllm's block
hash tree so full-prefix readouts resume on prefix hits without fresh prefill.

\section{Implementation}
\label{sec:impl}

We implement \sys in ${\sim}13\text{K}$ lines of Python extending \nnsight's tracing
frontend~\cite{fiottokaufman2025nnsight} on top of unmodified upstream
\vllm~\cite{kwon2023efficient,vllm2025v1} (Model Runner~V2) and PyTorch~\cite{paszke2019pytorch},
requiring no C++/CUDA engine patches or source forks. \sys exposes synchronous and asynchronous
in-process engines alongside a FastAPI HTTP server for remote trace submission and live template
registration. The authors designed, built, and
evaluated \sys's architecture, runtime mechanisms, and optimizations, using AI and coding agents to
assist with prototyping, coding, testing, and evaluation.

\paragraph{Engine integration and inherited capabilities.}
Inside each GPU worker, \sys registers custom worker and model-runner subclasses via \vllm's plugin
entry point, installs load-time Python shims over FlashAttention, FlashInfer, and Triton kernel
entry points (209--399~LoC per family, 1.5K total), rewrites a module's forward AST on demand when a hook targets intra-module expressions
(cached per module), and reuses \vllm's \tp/\ep/\pp NCCL groups alongside Gloo groups for
background \pp parameter shipping. Because interposition spans a narrow five-method runner seam, migrating \sys from \vllm's V1 runner
to Model Runner~V2 required under 150 lines of glue with zero core runtime changes, and inherits
multi-LoRA serving~\cite{chen2024punica} by unwrapping LoRA layers to infer \tp shard rules and
coalesce base and adapted calls.

\paragraph{Coroutine scheduling and template vectorization.}
\sys captures intervention blocks via AST extraction and closure serialization, carrying per-request
traces in request metadata and broadcasting registered templates and attached probe or \sae{}
modules between steps via \vllm's collective RPC. Inside the worker, per-request and group
coroutines run as stackful C greenlets on the forward thread, letting synchronous Python attribute
and slice expressions suspend across model boundaries without \texttt{async}/\texttt{await}.
Vectorized templates intercept tensor ops via
\texttt{\_\_torch\_function\_\_}, dispatching pointwise ops by ATen tags and segment reductions via
\texttt{index\_add\_} and \texttt{index\_reduce\_}.

\paragraph{Activation export, fault containment, and preemption.}
Following established harvesting practice~\cite{anderson2026interpretability,yu2026enabling}, \sys
decouples output transfer from the forward pass along two paths. Interactive readouts
(\texttt{.save()}) compact narrowed batch-buffer views so saved slices do not pin full batch storage
and deduplicate collection to \tp rank~0 per \pp stage. Bulk exports copy one contiguous buffer per
layer on a dedicated CUDA stream into bounded staging and shared pinned host memory that
backpressures when storage lags, flushing parallel \texttt{O\_DIRECT} shards via a standalone OS
writer process. Each coroutine runs inside an exception boundary (including
\texttt{OutOfMemoryError}) that unwinds only the offending request and returns its traceback, while
visit counters keep read-only and stateless requests step-aligned across KV preemption and
recomputation.

\newcommand{\nnceptorOffRange}{94--98\%}
\newcommand{\nnceptorOffDynRange}{34--78\%}
\newcommand{\nnceptorOffMaxSpeedup}{$9.2\times$}
\newcommand{\nnceptorWTwoExportSpeedup}{$3.2\times$--$5.7\times$}
\newcommand{\nnceptorWTwoVsDMI}{$1.33\times$}
\newcommand{\nnceptorOnlineFullGap}{27--44\%}
\newcommand{\nnceptorOnlineDynGap}{$1.5\times$--$2.5\times$}
\newcommand{\nnceptorScaleFourOhFiveSixFour}{85--94\%}
\newcommand{\nnceptorScaleFourOhFiveFull}{87--95\%}

\newcommand{\eqTwoHarvestStack}{89--91\%}
\newcommand{\eqTwoPrefillInlineGain}{$3.2\times$}
\newcommand{\eqTwoPrefillLensGain}{$4.1\times$}
\newcommand{\eqTwoHeteroCoalGain}{$1.84\times$}
\newcommand{\eqTwoHeteroVsVL}{$3.05\times$}
\newcommand{\eqTwoDecodeMonitorCoal}{$1.67\times$}
\newcommand{\eqTwoDecodeMonitorVec}{$1.88\times$}
\newcommand{\eqTwoKSweepGain}{$6.9\times$}
\newcommand{\eqTwoKSweepVsUncoal}{$20.1\times$}
\newcommand{\eqTwoSpanProbeGain}{$1.14\times$--$1.17\times$}

\newcommand{\eqThreePPBatchedTwo}{$0.62\times$--$0.80\times$}
\newcommand{\eqThreePPBatchedFour}{$0.66\times$--$0.85\times$}
\newcommand{\eqThreePPBatchedVsVL}{$3.0\times$--$4.9\times$}
\newcommand{\eqThreeElisionGain}{$28\times$--$44\times$}
\newcommand{\eqThreeElisionAsyncGain}{$35\times$--$58\times$}

\newcommand{\eqFourLongCtxNNceptor}{$1.01\times$}
\newcommand{\eqFourLongCtxBaselines}{$2.7\times$--$2.8\times$}

\newcommand{\eqFiveTapsNearGraph}{$1.16\times$--$1.22\times$}
\newcommand{\eqFiveTapsAll}{$1.89\times$}
\newcommand{\eqFiveMixedUnhooked}{$1.00\times$--$1.34\times$}
\newcommand{\eqFiveMixedVL}{$6.9\times$}
\newcommand{\eqFiveSaltedGain}{$3.9\times$--$4.0\times$}

\section{Evaluation}
\label{sec:evaluation}

We evaluate \sys to answer five questions:
\begin{enumerate}
\item How does \sys perform end-to-end across workloads, serving regimes, and model scales (\Cref{sec:eval-e2e})?
\item How well do site-level coalescing and template vectorization scale with batch concurrency, program diversity, and hooked depth (\Cref{sec:eval-coalescing})?
\item How effectively does \sys virtualize multi-GPU \tp, \ep, and \pp (\Cref{sec:eval-distributed})?
\item What fidelity and efficiency does boundary-state reconstruction achieve across serving kernels (\Cref{sec:eval-kernels})?
\item How well does \sys preserve CUDA graphs, prefix-cache isolation, and request non-interference (\Cref{sec:eval-runtime})?
\end{enumerate}

\subsection{Experimental Setup}
\label{sec:eval-setup}

\begin{figure*}[t!]
\centering
\includegraphics[width=\textwidth]{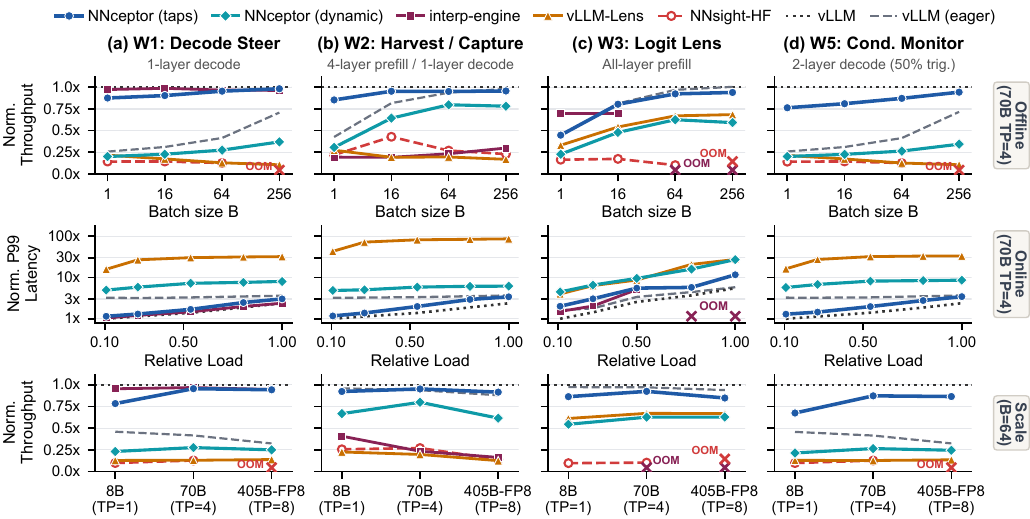}\par
\setlength{\abovecaptionskip}{4pt}
\caption{End-to-end serving performance normalized to version-matched unmodified \vllm. Row~2
normalizes P99 latency to low-load compiled \vllm (\nnsight-HF lacks continuous batching); Row~3
uses $B=64$ so \nnsight-HF completes on 8B/70B. Compiled \vllm~0.33.0 ($1.0\times$): offline
$B=1$/$256$ is 63/3.6k\,tok/s (W1, W5), 6.9k/15.0k (W2), 5.9k/14.9k (W3); online low-load P99 (max
load) is 1.28\,s at 56\,req/s (W1, W2, W5) and 98\,ms at 90\,req/s (W3); scale 8B/70B/405B is
5.6k/2.2k/1.2k\,tok/s (W1, W5) and 42k/15k/7.0k (W2, W3).}
\label{fig:eval-e2e}
\vspace{-4pt}
\end{figure*}

\paragraph{Hardware and software.}
Experiments run on an 8$\times$H100-80GB node with NVSwitch, 2\,TiB host DRAM, and an 8$\times$NVMe
RAID-0 array, NUMA-pinned per GPU slice.
\sys runs on unmodified \vllm~0.33.0~\cite{vllm2025v1} with PyTorch~2.14 and CUDA~13.0.

\paragraph{Models and baselines.}
We evaluate six open-weight models in \texttt{bfloat16}, using FP8 for 405B. Three dense Llama-3.1
models at 8B, 70B, and 405B~\cite{grattafiori2024llama} drive our cross-engine scaling and runtime
experiments across 1--8 GPUs, while three MoE models cover expert parallelism and specialized
serving kernels: DeepSeek-V2-Lite-16B-A2.4B~\cite{deepseekai2024deepseekv2} for MLA,
Qwen3.5-35B-A3B~\cite{qwen2026qwen35} for GDN, and
Nemotron-3-Nano-30B-A3B~\cite{nvidia2025nemotron3nano} for Mamba-2.
Our baselines cover each design point in \Cref{sec:bg-collisions}: unmodified \vllm in compiled and
forced-eager modes as the native serving ceiling and eager floor; \nnsight on HuggingFace
Transformers~\cite{fiottokaufman2025nnsight,wolf2020transformers} for eager toolkits;
\vllmlens~\cite{cooney2026vllmlens} for dynamic serving wrappers; and static plugins matched to
each task: in-graph steering, readouts, and patching via \interpengine~\cite{lin2026interpengine},
storage harvesting via \dmilib~\cite{yu2026enabling}, and $Q/K$ attention capture via
\mia~\cite{ko2026vllm,fang2026mia}, while \origami~\cite{blum2026origami} has not released its
custom kernel or per-request runtime beyond a \vllm~0.11 prototype (\Cref{sec:related}). Because each external baseline
targets a specific \vllm release, we run its latest version on its required \vllm~0.27--0.32
release and normalize to unmodified \vllm of that same release, which varies by $\le 1.0\%$ median
across versions (pinned versions and latencies in Appendix~B).

\paragraph{Workloads and protocol.}
\sys supports all forward-pass workloads in \nnbench~\cite{nnbench2026} (full support matrix in
Appendix~A); we benchmark six
representative workloads spanning each runtime bottleneck
over UltraChat-200k~\cite{ding2023enhancing} (W1 single-layer steering, W3 all-layer logit lens and
probes, W5 two-layer conditional monitoring at 50\% trigger rate, and online W2 decode capture),
WikiText-103~\cite{merity2016pointer} (offline 4-layer W2 harvesting matching \dmilib's range API),
MIB/IOI pairs (W4 patching), and contexts up to 32K tokens (W6 intra-kernel slices).
Generation workloads decode 64 greedy tokens for work parity.
Offline sweeps batch up to 256 prompts, and online serving drives open-loop Poisson arrivals over
256-request traces.
All \vllm engines reserve 85\% GPU memory with prefix caching off outside \Cref{sec:eval-runtime}.
\sys disables chunked prefill (\Cref{sec:virt-coroutines}) while baselines keep \vllm's default
($\le 1.2\%$ online P99 delta on unmodified \vllm~0.33.0).
Measurements use GPU-synchronized warmup and report medians across trials; bare intervention compute
adds $<2.2\%$ at $B=256$ across 8B--405B, passive reads preserve same-mode outputs, and readouts,
patching, and post-edit activations and logits match independent reference runs.

\subsection{End-to-End Serving Performance}
\label{sec:eval-e2e}

\Cref{fig:eval-e2e} compares \sys against white-box baselines and unmodified \vllm across offline
batching, online serving, and 8B--405B model scales, evaluating both \sys (taps) with vectorized
templates over startup-declared taps and \sys (dynamic) with ad-hoc eager traces.

\paragraph{Offline batching (Row~1).}
At saturated batching ($B=256$) on 70B, \sys (taps) retains \nnceptorOffRange{} of compiled \vllm
throughput across all four workloads as host dispatch amortizes across the batch.
Static compiled plugins match \vllm only inside their fixed catalog: \interpengine keeps pace on
single-layer steering, but stalls on IPC activation returns in harvesting, runs out of memory
cloning prompts on 80-layer logit lens, and omits conditional monitoring altogether.
Forced-eager wrappers preserve generality at steep cost, as per-request Python dispatch collapses
\vllmlens (\nnceptorOffMaxSpeedup{} slower than \sys) and padded batching causes \nnsight-HF to OOM at
large batches.

\sys avoids each cliff within one programmable engine.
On W2 harvesting, \sys achieves \nnceptorWTwoExportSpeedup{} higher throughput than \interpengine and
\vllmlens and \nnceptorWTwoVsDMI{} higher than dedicated \dmilib on 70B because staged direct-I/O
(\Cref{sec:impl}) avoids worker IPC returns and \dmilib's serial host copies.
On W5 monitoring, throughput holds steady across trigger rates under branchless masking, whereas
Python branches fall back to coalesced coroutines (\Cref{fig:eval-coalesce}c).
On W4 patching, \sys matches \interpengine and beats \vllmlens and \nnsight-HF by $2.8\times$ and
$4.3\times$ because piecewise graphs stay intact outside the patched layer rather than running two
eager passes.
Without tap registration, \sys (dynamic) retains \nnceptorOffDynRange{} of compiled \vllm, beating
\vllmlens on decode and harvesting (where \vllmlens pays per-step dispatch and IPC returns) while
trailing slightly on 80-layer prefill logit lens, where \vllmlens runs one shared batch hook per
layer without per-request coroutine hops.

\paragraph{Online serving (Row~2).}
Under open-loop Poisson arrivals up to \vllm's 70B capacity, \sys (taps) sustains full decode load
below forced-eager \vllm P99 across W1, W2, and W5, adding \nnceptorOnlineFullGap{} over compiled
\vllm at saturation.
Forced-eager \vllm plateaus across load because its fixed per-step Python dispatch floor masks batch
growth, whereas CUDA-graphed \vllm and \sys (taps) rise smoothly from low load to saturation.
By contrast, per-step eager dispatch and serialization push \vllmlens into saturation even at the
lowest offered rate, giving \sys (taps) $>9\times$ higher sustainable decode load under an
eager-\vllm SLO, while \interpengine omits W5, terminates early on decode capture, and OOMs cloning
prompts under logit-lens bursts.
On 80-layer online logit lens, \sys (taps) survives full load well ahead of \vllmlens, though 80
tap breaks fragment decode replay above forced-eager \vllm P99.
Unregistered \sys (dynamic) keeps P99 latency at \nnceptorOnlineDynGap{} of forced-eager \vllm on decode and
matches \vllmlens on logit lens.

\paragraph{Dense scale (Row~3).}
Across $D \in \{32, 80, 126\}$ layers from 8B to 70B and 405B-FP8 at $B=64$, forced-eager \vllm's
relative decode throughput drops from 46\% to 32\% of compiled \vllm because its $O(D)$ host layer
launches grow with depth while multi-GPU sharding and FP8 shorten per-layer GPU time.
\sys (taps) scales in the opposite direction: because it pays host mediation only at the $K$ tapped
sites ($O(K)$ rather than $O(D)$) while streaming W2's payload directly to disk, its relative
throughput rises from 67--92\% of compiled \vllm at 8B to 87--95\% at 70B and holds
\nnceptorScaleFourOhFiveSixFour{} at 405B-FP8 (\nnceptorScaleFourOhFiveFull{} at $B=256$).
Replicating 8B and 70B on A100-80GB preserves system ordering and lifts \sys (taps) to 94--99\% of
compiled \vllm at $B=256$ because longer GPU kernels hide host mediation; moving to H100 speeds up
\sys by $2.0\times$--$2.4\times$ while host-bound \vllmlens decode stalls below $1.1\times$
(full A100 comparison in Appendix~D).
External baselines instead break down with model size: \vllmlens crashes engine IPC at $B=256$ on
harvesting, \interpengine OOMs on 126-layer logit lens, and \nnsight-HF OOMs on W1, W3, and W5 under
dynamic FP8 dequantization fallback.

\subsection{Coalescing and Vectorization}
\label{sec:eval-coalescing}

\begin{figure}[t]
\centering
\includegraphics[width=\columnwidth]{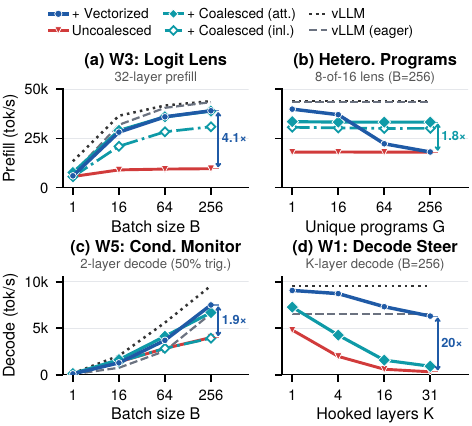}\par
\setlength{\abovecaptionskip}{4pt}
\caption{Coroutine coalescing and template vectorization (\Cref{sec:virt-coroutines}) on Llama-3.1-8B
under piecewise CUDA graphs vs.\ compiled and eager \vllm. \emph{Attached} overlaps \emph{vectorized}
in~(a); in~(b), each of $G$ programs samples 8 of 16 layers with a cross-layer condition; (d)~calls
no submodules, so \emph{inline} matches \emph{uncoalesced}.}
\label{fig:eval-coalesce}
\vspace{-4pt}
\end{figure}

\Cref{fig:eval-coalesce} isolates host mediation, site-level coalescing, and whole-template
vectorization on Llama-3.1-8B under piecewise CUDA graphs (fixed-eager runs follow the same
ordering, while compute-heavy W2 harvesting stacks within \eqTwoHarvestStack{} of compiled \vllm at
$B=256$).
On weight-bound shared readouts (\Cref{fig:eval-coalesce}a), uncoalesced execution stalls by
reloading unembedding weights per request; automatic barrier coalescing lifts inline Python by
\eqTwoPrefillInlineGain{}, and attached chunked helpers reach \eqTwoPrefillLensGain{}, matching
vectorization.
When $B=256$ requests span $G \in \{1, \dots, 256\}$ distinct 8-of-16 layer-subset programs with
cross-layer edits (\Cref{fig:eval-coalesce}b), vectorization leads through $G=16$ while templates
batch $B/G \ge 16$ requests, then slows at $G \ge 64$ as per-group \texttt{vmap} wrapper dispatch
stops amortizing over small groups; plain site-level coalescing avoids \texttt{vmap} overhead and
holds throughput within $2\%$ across $G$ at \eqTwoHeteroCoalGain{} over un-gated vectorization and
\eqTwoHeteroVsVL{} over \vllmlens, which loses shared-hook batching on distinct programs, with
similar stability across up to 32 distinct $8\times$ \sae{}s (extended sweeps in Appendix~C).
Conversely, on memory-bound decode under shared policies, per-request coroutine hops erode
CUDA-graph gains with $B$ and $K$.
In conditional monitoring (\Cref{fig:eval-coalesce}c), inline coalescing matches uncoalesced
elementwise ops and attached helpers reach \eqTwoDecodeMonitorCoal{} at $B=256$, while branchless
vectorization crosses above past $B=64$ to \eqTwoDecodeMonitorVec{} once $O(1)$ group dispatch
amortizes evaluating both branches.
Across $K=1..31$ steered layers at $B=256$ (\Cref{fig:eval-coalesce}d), attached coalescing drops
below eager \vllm by $K=4$ under $O(B \cdot K)$ greenlet hops, whereas $O(K)$ vectorization stays
above eager \vllm through $K=16$ and reaches \eqTwoKSweepGain{} over attached coalescing and
\eqTwoKSweepVsUncoal{} over uncoalesced execution.

The same scaling holds across full-depth sweeps and span-bounded operators.
Up to all 32 layers at $B=256$, vectorized \sys completes every sweep without OOM while
\interpengine OOMs at $K=32$ on harvesting and decode capture ($O(K)$ resident GPU captures before
draining) and \nnsight-HF OOMs from $K=1$ across the padded UltraChat sweeps, and barrier coalescing
raises variable-length span-bounded probe throughput by \eqTwoSpanProbeGain{}.

\subsection{Distributed Virtualization}
\label{sec:eval-distributed}

\begin{figure}[t]
\centering
\includegraphics[width=\columnwidth]{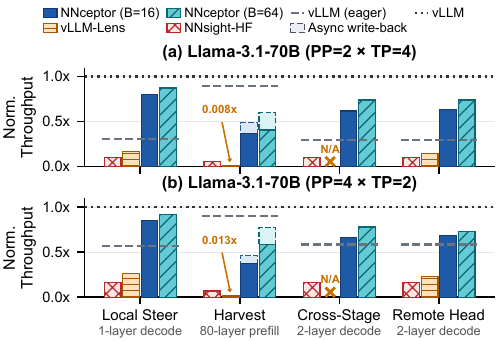}\par
\setlength{\abovecaptionskip}{4pt}
\caption{Pipeline-parallel throughput on Llama-3.1-70B normalized to version-matched compiled
\vllm (dashed caps show eager \vllm at $B=16$; N/A marks unsupported cross-stage monitoring in
\vllmlens). On W2 harvesting, solid bars report durable direct-I/O commits and dashed extensions
report async host-buffer completion.}
\label{fig:eval-distributed}
\vspace{-4pt}
\end{figure}

\Cref{fig:eval-distributed} evaluates \pp virtualization on Llama-3.1-70B.
At $B=16$, \sys sustains \eqThreePPBatchedTwo{} of compiled \vllm throughput on \pp$=2\times$\tp$=4$
and \eqThreePPBatchedFour{} on \pp$=4\times$\tp$=2$ across decode patterns (rising to
$0.73\times$--$0.91\times$ at $B=64$), beating forced-eager \vllm everywhere and running
\eqThreePPBatchedVsVL{} faster than \vllmlens and $4.0\times$--$7.9\times$ faster than
sequential-stage \nnsight-HF, because in-band slice relay, cached head shards, and skipped
post-sampling waits (\Cref{sec:virt-distributed}) keep concurrent CUDA-graphed microbatches intact
while \vllmlens forces eager execution without cross-stage relay.
Unvectorized cross-stage conditional writes likewise match single-stage post-edit activations
($>0.99998$ cosine, $100\%$ top-1).
On 80-layer harvesting (W2), avoiding cross-stage activation relay via stage-local export elision
and parallel direct-I/O shards speeds up \sys by $54\times$--$74\times$ at $B=1$--$4$, whereas
un-elided relay OOMs by $B=16$.
At $B=16$, bounded pinned staging decouples request completion in host memory from durable NVMe
flushes, delivering \eqThreeElisionAsyncGain{} (async completion) and \eqThreeElisionGain{} (durable
commit) higher throughput than \vllmlens's worker-to-driver IPC return.

We also evaluate \tp and \ep shard virtualization across 2--8 GPUs.
At $B=64$ on Llama-3.1-70B (\tp$=4$), idle taps add $<1\%$ with zero extra collectives, 4-rank
assembly of sharded QKV outputs and MLP down-projection inputs preserves 100\% token parity ($<1.5\%$
prefill and ${\sim}6\%$ decode overhead), and \tp$=8$ holds $0.71\times$--$0.76\times$ of compiled
\vllm across W1 and W5.
On Qwen3.5-35B-A3B across compiled \ep$=2, 4, 8$, \sys sustains $0.78\times$--$0.85\times$ of
compiled \vllm throughput on batched ($B=16$) all-layer logit lens and preserves cross-rank
agreement on routed-expert slices with zero extra collectives on unhooked layers.

\subsection{Materializing Intra-Kernel Slices}
\label{sec:eval-kernels}

\begin{figure}[t]
\centering
\includegraphics[width=\columnwidth]{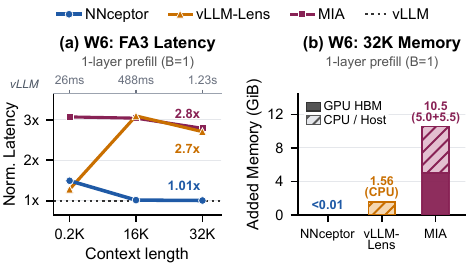}\par
\setlength{\abovecaptionskip}{4pt}
\caption{Long-context FA3 attention-slice reconstruction on Llama-3.1-8B ($B=1$, observing one
mid-depth layer, last query over last 16 keys of head~0): (a)~end-to-end forward latency normalized
to each engine's version-matched unmodified \vllm (top-axis ticks show unmodified \vllm latency);
(b)~32K added memory footprint (GPU HBM and CPU/host RAM) over same-mode unmodified execution.}
\label{fig:eval-kernels}
\vspace{-4pt}
\end{figure}

Across all five production H100 serving kernels in \Cref{tab:kernel-sites}, \sys invokes each
kernel untouched over compact boundary footprints.
Under compiled taps at $B=64$, idle shims add 3.2--3.8\% decode TPOT over compiled \vllm on dense
FA3 and preserve piecewise graph replay on hybrid MLA/SSM/MoE models for $4.5\times$--$7.8\times$
lower decode TPOT than forced-eager \vllm; outputs remain
bitwise identical to same-mode unmodified \vllm, and reconstructed slices match exact
\texttt{float32} formulas on the same in-flight kernel inputs within native kernel precision ($>0.99999$
cosine similarity across all five; $\le 4.1\times 10^{-6}$ relative $\ell_2$ on
\texttt{float32}-accumulated FA3 and MLA).
Active single-layer slice reconstruction adds $+1.5$--$3.7$\,ms on FA3 across up to 32 heads and
16K keys, $+2.7$--$9.9$\,ms across MLA decode and prefill, and $+6.3$--$32.9$\,ms across 1K Mamba-2,
GDN, and Fused MoE slices (per-kernel breakdown in Appendix~E).
By contrast, falling back to eager \texttt{bfloat16} attention compounds through discrete MoE routing on
DeepSeek-V2-Lite into 44.9\% relative $\ell_2$ error and flips the top-attended key on a quarter of
prompts.
Neither \mia nor \vllmlens supports MLA, GDN, Mamba-2, or Fused MoE, and eager \nnsight-HF exposes
only final prompt states on GDN.

On FA3 (\Cref{fig:eval-kernels}), one-shot trace RPC puts \sys slightly above hand-sliced \vllmlens
at 0.2K tokens, where $Q/K$ CPU offload is tiny.
By 32K tokens, \texttt{lse}-decoupled slicing reads only the 16 queried keys and flattens to
\eqFourLongCtxNNceptor{} of unmodified latency with $<0.01$\,GiB added memory, whereas both baselines
reach \eqFourLongCtxBaselines{} (\mia reserves a $10.5$\,GiB GPU+host pool; hand-sliced \vllmlens
offloads $1.56$\,GiB of $Q/K$ to CPU, or $122$\,GiB under full replay).

\subsection{Graphs, Caching, and Non-Interference}
\label{sec:eval-runtime}

\begin{figure}[t]
\centering
\includegraphics[width=\columnwidth]{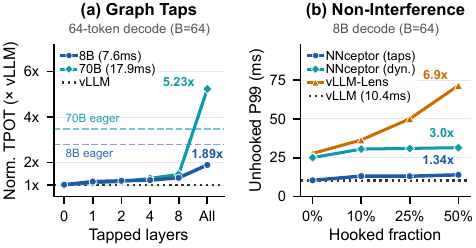}\par
\setlength{\abovecaptionskip}{4pt}
\caption{Runtime preservation and non-interference (\Cref{sec:opt-runtime}) at $B=64$:
(a)~piecewise CUDA-graph median decode TPOT under active steering across $K \ge 1$ taps ($K=0$ idle
$<1\%$) normalized to compiled \vllm on Llama-3.1-8B (\tp$=1$, 32 layers) and Llama-3.1-70B
(\tp$=4$, 80 layers); (b)~unhooked request P99 TPOT on 8B under mixed traffic.}
\label{fig:eval-runtime}
\vspace{-4pt}
\end{figure}

\Cref{fig:eval-runtime} verifies that \sys preserves compiled graphs across model scales and
avoids interfering with co-scheduled requests at $B=64$.
Static-buffer tap replay (\Cref{fig:eval-runtime}a) avoids \vllm's $2.8\times$--$3.5\times$ eager
decode TPOT cliff, holding practical 1--4 active-tap deployments on a flat plateau within
\eqFiveTapsNearGraph{} of full-graph \vllm decode TPOT on 8B and $1.11\times$--$1.30\times$ on 70B
(\tp$=4$) and keeping decode TPOT $2.1\times$--$2.4\times$ lower than eager through 8 taps.
Tapping all 32 layers on 8B still beats eager at \eqFiveTapsAll{} decode TPOT, whereas active
steering across all 80 layers during multi-GPU 70B decode splits graphs too finely ($5.23\times$
vs.\ $3.49\times$ eager TPOT), delineating sparse decode hooks in taps mode from full-model decode
sweeps in dynamic mode while large-batch prefill bypasses graph replay.
In heterogeneous $B=64$ batches mixing unhooked traffic with steering, probing, readout, and ad-hoc
traces (\Cref{fig:eval-runtime}b), \sys (taps) keeps unhooked P99 TPOT within \eqFiveMixedUnhooked{}
up to 50\% hooked load because tapped graph segments narrow edits to hooked request spans.
Without taps, \sys (dynamic) pays the eager floor, whereas \vllmlens degrades unhooked P99 to
\eqFiveMixedVL{} by forcing eager execution and serializing request callbacks.

We also verify prefix caching, on-demand AST hooks, and KV preemption.
Over a shared 2K-token system prompt, salted block hashing preserves \eqFiveSaltedGain{} warm-cache
TTFT speedups for unhooked and same-template traffic while routing ad-hoc traces to fresh prefill,
cutting KV pollution from 100\% to 0\%.
On-demand AST rewriting adds $<1\%$ to uninstrumented dynamic requests, and visit counters preserve
step-aligned outputs across forced KV preemption in both modes.

\section{Related Work}
\label{sec:related}

\paragraph{Eager interpretability toolkits and \nnsight.}
Toolkits such as baukit~\cite{bau2022baukit}, \transformerlens~\cite{nanda2022transformerlens}, and
\pyvene~\cite{wu2024pyvene} hook eager PyTorch models for caller-driven, static-batch execution at
up to $154\times$ lower multi-GPU throughput than serving engines~\cite{nnbench2026,anderson2026interpretability}.
\sys adopts the client-side deferred tracing interface of \nnsight and
\ndif~\cite{fiottokaufman2025nnsight}, replacing eager static graphs and threaded hooks with
single-threaded coroutines over batched, distributed, compiled workers.

\paragraph{Programmable serving and dynamic batching.}
\sglang~\cite{zheng2024sglang}, Pie~\cite{gim2025pie}, and BOA~\cite{lin2026principled,lin2026agent}
orchestrate control flow, tree search, and KV reuse \emph{around} an opaque forward pass; \sys is
complementary, bringing programmability \emph{inside} the forward pass. Whereas dynamic graph auto-batchers~\cite{neubig2017dynet} batch deferred computation graphs and
multi-tenant LoRA engines~\cite{chen2024punica} batch fixed adapters, \sys coalesces imperative
Python module calls at layer boundaries and vectorizes templates over unpadded spans.

\paragraph{Serving-native plugins and customizable kernels.}
Static plugins such as \mia~\cite{ko2026vllm,fang2026mia} bind one baked capture or steering worker per
engine, while \origami~\cite{blum2026origami} compiles static DSL Triton kernels and a threshold-attention
kernel into a forked \vllm graph ahead of launch, and FlexAttention~\cite{dong2025flex} and
FlashInfer~\cite{ye2025flashinfer} compile per-kernel score modifiers; \sys instead virtualizes
late-bound Python across \tp/\ep/\pp and reconstructs slices over five unmodified kernels.

\paragraph{Dynamic instrumentation and auxiliary execution.}
DTrace~\cite{cantrill2004dtrace}, dynamic deoptimization~\cite{holzle1992debugging}, and
Orbit~\cite{jing2022orbit} observe live production processes at low fast-path cost via dynamic
probes, lazy state reconstruction, and sparse page sync. \sys adapts this on-demand philosophy from
CPU runtimes to batched multi-GPU serving over compiled graphs and fused kernels.

\section{Conclusion}
\label{sec:conclusion}

\sys brings single-request Python white-box programmability to production LLM serving engines
without disabling serving optimizations, virtualizing per-request coroutines and materializing states
on demand so unmodified \vllm supports interactive research, batch sweeps, and live monitors.

\paragraph{Limitations and future work.}
Three boundaries remain. First, staying above unmodified engines limits virtualization: opaque
kernels without boundary states cannot decouple slice recovery, stateful intra-kernel edits must
re-run scans, piecewise graphs need startup tap declarations, and general prefix reuse requires
deeper block-manager support beyond cache salts. Second, production inference engines execute
forward-only without autograd tapes, leaving backward-gradient workloads out of scope. Third,
running unconstrained Python in the worker's CUDA context complicates chunked prefill and automatic
KV-invariance tracking under arbitrary indexing, assumes deterministic SPMD control flow, and omits
process isolation, memory quotas, and untrusted sandboxing, targeting internal or curated APIs.

\bibliographystyle{plain}
\bibliography{refs}

\clearpage
\appendix
\renewcommand{\thesection}{\Alph{section}}
\renewcommand{\thetable}{\Alph{section}.\arabic{table}}
\renewcommand{\thefigure}{\Alph{section}.\arabic{figure}}
\crefformat{section}{Appendix~#2#1#3}
\Crefformat{section}{Appendix~#2#1#3}
\makeatletter
\@addtoreset{table}{section}
\@addtoreset{figure}{section}
\makeatother

\twocolumn[\begin{center}{\Large\bf Appendix}\end{center}\vspace{0.6em}]

This appendix provides supplementary methodological specifications and extended experimental
measurements for \sys, organized into Appendices~A--E to mirror the main
sections:
\Cref{sec:supp-workloads} specifies coverage across all 13 \nnbench~\cite{nnbench2026} workloads and
formalizes \sys's vectorized-template acceptance rules (\S4.1);
\Cref{sec:supp-baselines} lists the pinned baseline container roster, cross-version unmodified \vllm
denominators, and off-plot W4 patching and W2 harvesting comparisons (\S\S7.1 and~7.2);
\Cref{sec:supp-coalesce} plots the W2 harvesting ablation, $8\times$ \sae{} program-heterogeneity
sweep, and conditional trigger-rate sweep (\S\S7.2 and~7.3);
\Cref{sec:supp-a100} presents the second-machine A100-vs.-H100 scaling study across 8B and 70B
models alongside direct host-dispatch microbenchmarks (\S\S7.2 and~7.3); and
\Cref{sec:supp-kernels} tabulates numerical fidelity, idle shim overhead, and active slice
latencies across all five H100 kernel families alongside distributed shard, pipeline-write, caching,
AST-hook, and preemption checks (\S\S7.4--7.6).

\section{Workload Support and Template Rules}
\label{sec:supp-workloads}

\begin{table*}[!t]
\caption{Support across all 13 \nnbench~\cite{nnbench2026} white-box workloads (\cmark: supported in
worker; \pmark: partial catalog, single-position restriction, or off-engine host/driver fallback;
\xmark: unsupported by API or inference runtime). The right column maps the six representative
workloads (W1--W6) benchmarked in \S7 to their primary runtime bottleneck.}
\label{tab:supp-support}
\centering
\footnotesize
\setlength{\tabcolsep}{2.2pt}
\renewcommand{\arraystretch}{1.09}
\begin{tabular}{@{}llccccccl@{}}
\toprule
& & \multicolumn{5}{c}{\textbf{\vllm-Backed Serving Systems}} & \textbf{Eager} & \\
\cmidrule(lr){3-7} \cmidrule(lr){8-8}
\textbf{Primitive} & \textbf{\nnbench Workload}
  & \textbf{\sys}
  & \textbf{\vllmlens}
  & \textbf{\interpengine}
  & \textbf{\dmilib}
  & \textbf{\mia}
  & \textbf{\nnsight-HF}
  & \textbf{\S7 Role / Bottleneck Tested} \\
\midrule
\multirow{2}{*}{Readout}
  & Logit lens (all-layer \texttt{lm\_head}) & \cmark & \cmark & \cmark & \xmark & \pmark & \cmark & \textbf{W3}: shared weight-reload \& IPC \\
  & Jacobian lens / DAS apply ($J_\ell h_\ell$) & \cmark & \cmark & \pmark & \xmark & \pmark & \cmark & Attached readout coalescing (\S4.1) \\
\midrule
\multirow{6}{*}{Edit}
  & Representation steering (prefill) & \cmark & \cmark & \pmark & \xmark & \pmark & \cmark & Single-step prefix subset of W1 \\
  & Decode steering (norm-calibrated) & \cmark & \cmark & \cmark & \xmark & \pmark & \cmark & \textbf{W1}: multi-step decode \& graph taps \\
  & Conditional probe + decode steer & \cmark & \cmark & \xmark & \xmark & \xmark & \cmark & \textbf{W5}: conditional branch \& cross-\pp \\
  & Component ablation (\texttt{attn}/\texttt{mlp}) & \cmark & \pmark & \xmark & \xmark & \xmark & \cmark & Sharded submodule hooks (\S7.4) \\
  & Activation patching (clean/corrupt) & \cmark & \cmark & \pmark & \xmark & \xmark & \cmark & \textbf{W4}: two-pass state transplant (\S7.2) \\
  & Multi-step decode patching & \cmark & \cmark & \xmark & \xmark & \xmark & \cmark & Stateful \texttt{t.iter} extension of W4 \\
\midrule
\multirow{3}{*}{Record}
  & Bulk prefill activation export & \cmark & \cmark & \cmark & \cmark & \cmark & \cmark & \textbf{W2} (offline): PCIe/NVMe export \\
  & Multi-step decode trajectory capture & \cmark & \cmark & \pmark & \xmark & \cmark & \cmark & \textbf{W2} (online): streaming decode \\
  & Intra-kernel slice (\texttt{attn}/SSM/MoE) & \cmark & \pmark & \pmark & \xmark & \pmark & \pmark & \textbf{W6}: SRAM-elided state recovery \\
\midrule
\multirow{3}{*}{Gradient}
  & Attribution patching ($h \odot \nabla_h M$) & \xmark & \xmark & \xmark & \xmark & \xmark & \cmark & Out of scope (autograd tape; \S2.1) \\
  & Distributed alignment search (train) & \xmark & \xmark & \xmark & \xmark & \xmark & \cmark & Out of scope (backward train) \\
  & Per-layer Jacobian export ($\partial h_\ell / \partial h_0$) & \xmark & \xmark & \xmark & \xmark & \xmark & \cmark & Out of scope (backward VJPs) \\
\bottomrule
\end{tabular}
\vspace{-4pt}
\end{table*}

\paragraph{Coverage across the \nnbench suite.}
\Cref{tab:supp-support} maps all 13 standardized workloads from \nnbench~\cite{nnbench2026} (plus
the composed two-layer conditional monitor W5 from Figure~1a of the main paper) across \sys and our five
evaluated baselines.
\sys supports all 10 forward-pass workloads in the benchmark suite while excluding the three
backward-gradient workloads.
This boundary reflects the forward-only execution contract of production serving engines: \vllm
workers execute inside \texttt{torch.inference\_mode()}, which omits autograd tapes and reuses
activation buffers in place across layers, blocking backward gradient propagation across all five
\vllm-backed systems alike.
Among the 10 forward workloads, our six evaluation workloads (W1--W6) span every distinct systems
bottleneck: per-step decode mediation (W1), high-volume device-to-storage and decode streaming (W2),
weight-bound all-layer module calls (W3), cross-pass causal state transplants (W4), data-dependent
cross-layer branching (W5), and intra-kernel state reconstruction (W6).

By contrast, static serving plugins fail whenever a workload exceeds their pre-wired operator
catalogs.
\interpengine~\cite{lin2026interpengine} supports compiled token-norm steering, top-$k$ logit lens,
and single-position patching, but lacks data-dependent conditional operators (W5), 2D $[T, d]$ span
patching, and submodule zeroing, while its \texttt{mean\_norm} prefill steering requires a two-pass
host round-trip.
\mia~\cite{ko2026vllm,fang2026mia} captures layer states and standard $Q/K$ projections, but its
Triton steering kernel adds fixed scalar weights rather than runtime activation-norm-calibrated
vectors and binds a single static hook configuration per engine.
\dmilib~\cite{yu2026enabling} specializes exclusively in asynchronous activation harvesting, and
none of \vllmlens, \interpengine, or \mia virtualizes MLA latent decode, chunked GDN/Mamba-2 states,
or fused MoE workspaces.

\begin{table}[!t]
\caption{Vectorized template tensor lifting rules (\S4.1). Operations outside these rules raise
\texttt{NotVectorizable} at registration and run via coalesced per-request coroutines.}
\label{tab:supp-vec-rules}
\centering
\footnotesize
\setlength{\tabcolsep}{3.8pt}
\renewcommand{\arraystretch}{1.12}
\begin{tabular}{@{}lp{5.35cm}@{}}
\toprule
\textbf{Construct} & \textbf{Group Lifting Rule over $B_g$ Requests ($N_g = \sum_i n_i$)} \\
\midrule
\texttt{Tokens} $[N_g, \dots]$ & Unpadded concatenation of each request's active step rows $[n_i, \dots]$; zero-copy view when spans are contiguous in $[N_{\text{tok}}, d]$, index-gathered otherwise. \\
\texttt{Requests} $[B_g, \dots]$ & One slot per active request in the template group; produced by token-axis boundary indexing or segment reductions. \\
Pointwise \& views & ATen \texttt{pointwise}-tagged ops, dtype/device casts, non-token reductions, \texttt{x @ W}, \texttt{torch.where}, and row-preserving views run flat on $[N_g, \dots]$. \\
Token indexing & \texttt{x[0]}, \texttt{x[-1]}, \texttt{x[-1:]} gather each request's boundary token via step span offsets into \texttt{Requests} $[B_g, \dots]$. \\
Segment reductions & Token-axis \texttt{sum}, \texttt{mean}, \texttt{amax}, \texttt{amin} lower in \texttt{float32} via \texttt{index\_add\_} / \texttt{index\_reduce\_} into $[B_g, \dots]$ and broadcast back via \texttt{token\_to\_req}. \\
Per-request ops & Non-pointwise calls on \texttt{Requests} lower via \texttt{torch.vmap}; token-wise submodules and \texttt{.export()} run once on packed $[N_g, \dots]$ or $[B_g, \dots]$. \\
Refused forms & Host Python branches on tensor values (\texttt{bool(x)}), cross-step Python mutation outside saved lists, non-token-wise module calls, and cross-row convolutions. \\
\bottomrule
\end{tabular}
\end{table}

\paragraph{Vectorized template acceptance rules.}
\Cref{tab:supp-vec-rules} summarizes the \texttt{\_\_torch\_function\_\_} lifting rules used by
\texttt{model.edit(vectorized=True)} (\S4.1).
A vectorized template executes once per engine step across all active requests sharing that
registration ID, regardless of whether co-scheduled requests are in prefill ($n_i > 1$ rows) or
autoregressive decode ($n_i = 1$ row), without padding ragged prompts.
When a program contains host-dependent Python control flow (such as \texttt{if score > tau:} in
Figure~1a of the main paper) or mutates arbitrary Python state across decode steps, registration refuses
vectorization deterministically and executes the unmodified block as per-request greenlet coroutines
with automatic site-level barrier coalescing.

\section{Pinned Baselines and Absolute Metrics}
\label{sec:supp-baselines}

\begin{table*}[!t]
\caption{Pinned container roster and unmodified compiled \vllm cross-version latencies at $B=256$ on
Llama-3.1-70B (\tp$=4$). Stock \vllm speeds agree within $1.0\%$ median ($3.2\%$ max across all
batch sizes and models).}
\label{tab:supp-baselines}
\centering
\footnotesize
\setlength{\tabcolsep}{3.8pt}
\renewcommand{\arraystretch}{1.11}
\begin{tabular}{@{}llllrrrr@{}}
\toprule
& & & & \multicolumn{4}{c}{\textbf{Stock Compiled \vllm Latency on 70B (\tp$=4$, $B=256$)}} \\
\cmidrule(lr){5-8}
\textbf{System} & \textbf{Pinned Release} & \textbf{Backing Engine} & \textbf{Worker Mode}
  & \textbf{W1 (ms)} & \textbf{W2 (ms)} & \textbf{W3 (ms)} & \textbf{W5 (ms)} \\
\midrule
\sys (taps / dynamic) & Paper artifact & \vllm~0.33.0 & Piecewise CG / Eager & 4,561.9 & 3,103.2 & 2,892.4 & 4,589.2 \\
\mia (\vllmhook) & 1.0.1 / 1.0.2 & \vllm~0.32.0 & Compiled / Custom hook & 4,542.6 & 3,088.1 & 2,884.0 & 4,560.4 \\
\vllmlens & 1.3.0 & \vllm~0.30.0 & Forced eager (\texttt{Hook}) & 4,587.1 & 3,104.0 & 2,874.9 & 4,572.2 \\
\interpengine & 1.14.3 & \vllm~0.28.0 & Piecewise CG (\texttt{static}) & 4,545.5 & 3,111.0 & 2,881.2 & 4,551.8 \\
\dmilib & 1.2.0 & \vllm~0.27.1 (fork) & Compiled (async export) & N/A & 3,040.5 & N/A & N/A \\
\nnsight-HF & 0.8.1 & Transformers~5.19 & Eager PyTorch (\texttt{sdpa}) & \multicolumn{4}{c}{\emph{Normalized to \vllm~0.33.0 reference ceiling}} \\
\bottomrule
\end{tabular}
\end{table*}

\paragraph{Cross-version baseline stability and absolute anchors.}
\Cref{tab:supp-baselines} reports the pinned container versions and unmodified compiled \vllm
latencies on Llama-3.1-70B (\tp$=4$, $B=256$) across all evaluated releases.
Unmodified \vllm latencies across versions 0.27.1 through 0.33.0 agree within $0.4$--$1.0\%$ at
$B=256$ (for example, $4{,}542.6$--$4{,}587.1$\,ms on 64-token W1 decode, corresponding to
$3{,}572$--$3{,}607$\,output tok/s, and $2{,}874.9$--$2{,}892.4$\,ms on 80-layer W3 prefill).
Normalizing each external baseline to its own version-matched stock \vllm therefore isolates
intervention overhead without confounding minor engine-release differences.
In absolute wall-clock latency at $B=256$ on 70B (\tp$=4$), \sys (taps) completes W1 in
$4{,}642.8$\,ms ($0.98\times$ stock \vllm, vs.\ $4{,}718.7$\,ms in \interpengine and $43{,}162.1$\,ms
in \vllmlens), W2 in $3{,}242.2$\,ms ($0.96\times$, vs.\ $4{,}267.8$\,ms in \dmilib,
$10{,}387.6$\,ms in \interpengine, and $18{,}324.1$\,ms in \vllmlens), W3 in $3{,}077.7$\,ms
($0.94\times$, vs.\ $4{,}199.3$\,ms in \vllmlens and OOM in \interpengine), and W5 in
$4{,}867.1$\,ms ($0.94\times$, vs.\ $42{,}858.1$\,ms in \vllmlens).

\paragraph{Off-plot W4 patching, W2 harvesting, and chunked prefill.}
On interactive activation patching (W4, clean-to-corrupt residual transplant on MIB/IOI pairs), \sys
(taps) achieves $53.7$\,ms median pair latency on Llama-3.1-70B (\tp$=4$) and $31.3$\,ms on
Llama-3.1-8B (\tp$=1$), matching compiled \interpengine ($54.5$\,ms on 70B, $30.8$\,ms on 8B) while
running $2.8\times$ faster than \vllmlens ($154.2$\,ms on 70B) and $4.3\times$ faster than
\nnsight-HF ($234.1$\,ms on 70B).
\sys matches \interpengine because piecewise graph segments stay intact outside the patched layer,
whereas \vllmlens and \nnsight-HF pay per-layer eager Python dispatch across both forward passes.
On 4-layer 70B harvesting (W2, $B=256$), \sys reaches $1.33\times$ higher version-normalized
throughput than dedicated \dmilib ($0.96\times$ vs.\ $0.71\times$ stock \vllm) because \sys
coalesces one contiguous buffer per layer into shared pinned staging and flushes parallel
\texttt{O\_DIRECT} shards across the NVMe array.
Finally, comparing unmodified \vllm~0.33.0 with chunked prefill enabled versus disabled under online
70B Poisson arrivals up to saturation ($56$\,req/s) changes end-to-end P99 latency by at most
$1.2\%$, confirming that disabling multi-step chunked prefill does not skew our serving comparisons.

\section{Extended Coalescing and Scaling Plots}
\label{sec:supp-coalesce}

\begin{figure*}[!t]
\centering
\includegraphics[width=\textwidth]{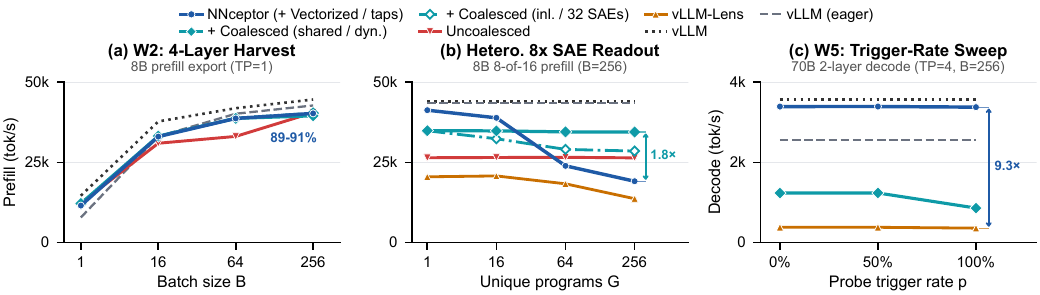}\par
\setlength{\abovecaptionskip}{4pt}
\caption{Extended coalescing, operator-diversity, and conditional trigger-rate ablations:
(a)~4-layer prefill harvesting (W2) on Llama-3.1-8B across batch size $B$;
(b)~8-of-16 sampled layer-subset $8\times$ \sae{} readout ($[4096 \to 32768]$) at $B=256$ across
$G \in \{1, 16, 64, 256\}$ distinct programs, comparing shared-\sae{} coalescing, 32 distinct
per-program \sae{}s, vectorization, uncoalesced coroutines, and \vllmlens;
(c)~2-layer conditional decode monitoring (W5) on Llama-3.1-70B (\tp$=4$, $B=256$) across probe
trigger rates $p \in \{0\%, 50\%, 100\%\}$.}
\label{fig:supp-coalesce}
\vspace{-4pt}
\end{figure*}

\paragraph{Prefill harvesting and $8\times$ \sae{} program heterogeneity.}
\Cref{fig:supp-coalesce}a plots the compute-heavy 4-layer prefill harvesting regime (W2) summarized
inline in \S7.3: at $B=256$, uncoalesced, inline-coalesced, attached-coalesced, and vectorized
execution all stack within $89$--$91\%$ ($39.5\text{k}$--$40.5\text{k}$\,tok/s) of compiled \vllm
because asynchronous \texttt{O\_DIRECT} export and large prefill GEMMs already amortize per-request
host coroutine switches.
\Cref{fig:supp-coalesce}b complements Figure~7b of the main paper by replacing \texttt{lm\_head} with
an $8\times$ overcomplete \sae{} encoder ($[4096 \to 32768]$, $256$\,MiB \texttt{bfloat16} weights)
across $G \in \{1, 16, 64, 256\}$ distinct 8-of-16 layer-subset programs at $B=256$.
Vectorized templates (running atop site-level coalescing) lead at $G=1..16$
($41.2\text{k} \to 38.9\text{k}$\,tok/s) while each template batches $B/G \ge 16$ requests, but fall
by $54\%$ to $19.1\text{k}$\,tok/s at $G=256$ (below uncoalesced greenlets at $26.4\text{k}$\,tok/s)
because singleton groups ($B/G=1$) still pay unamortized \texttt{\_\_torch\_function\_\_} and
\texttt{torch.vmap} dispatch overhead per group even while \sae{} calls coalesce underneath.
By contrast, site-level barrier coalescing over a shared \sae{} holds throughput flat within $1.2\%$
from $G=1$ to $G=256$ ($34.9\text{k} \to 34.5\text{k}$\,tok/s, $1.80\times$ faster than vectorized
templates and $2.52\times$ faster than \vllmlens at $13.7\text{k}$\,tok/s), and assigning programs
across 32 distinct $256$\,MiB \sae{} dictionaries ($8$\,GiB total auxiliary weights) still retains
$28.5\text{k}$\,tok/s at $G=256$ by dynamically batching the ${\sim}B/32$ requests colliding on each
dictionary.
On variable-length span-bounded attention-pooling and exponentially weighted probes ($B=256$ on 8B),
site-level coalescing similarly reduces wall-clock latency from $1{,}680$--$1{,}735$\,ms to
$1{,}468$--$1{,}484$\,ms ($1.14\times$--$1.17\times$ speedup) by packing ragged spans into one
batched operator launch.

\paragraph{Trigger-rate sensitivity.}
\Cref{fig:supp-coalesce}c sweeps the W5 harm-probe trigger probability $p \in \{0\%, 50\%, 100\%\}$
on Llama-3.1-70B (\tp$=4$, $B=256$).
\sys (taps) sustains $3{,}375$--$3{,}391$\,output tok/s ($<0.5\%$ variation, $94$--$95\%$ of
compiled \vllm and $9.3\times$ faster than \vllmlens at $p=100\%$) because branchless
\texttt{torch.where} masking executes a constant $O(K)$ GPU schedule independent of which requests
trigger.
Unvectorized \sys (dynamic) instead evaluates Python \texttt{if} branches in coalesced coroutines,
running faster at $p \le 50\%$ ($1{,}237$\,tok/s) than at $p = 100\%$ ($862$\,tok/s) because
untaken branches skip the downstream steering site altogether.

\section{Cross-Platform Scaling: A100 vs.\ H100}
\label{sec:supp-a100}

\begin{figure*}[!t]
\centering
\includegraphics[width=\textwidth]{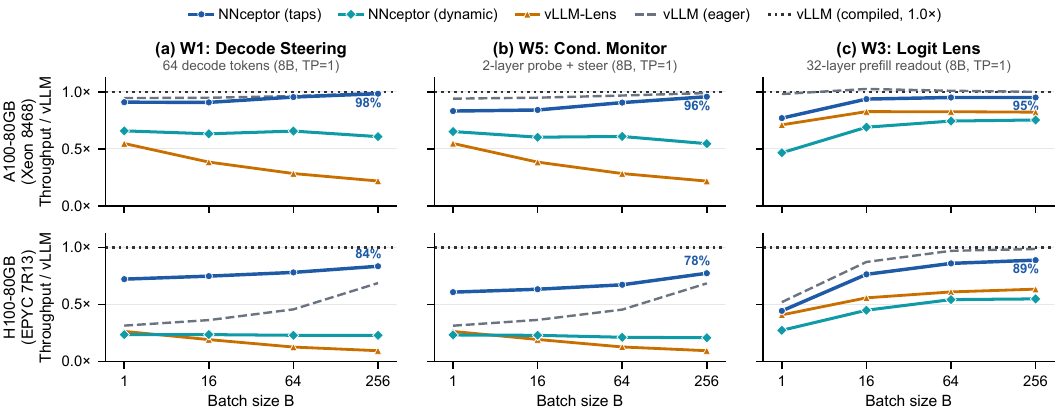}\par
\setlength{\abovecaptionskip}{4pt}
\caption{Cross-platform end-to-end throughput on Llama-3.1-8B (\tp$=1$, 256 UltraChat prompts)
normalized to version-matched unmodified compiled \vllm across batch sizes $B \in \{1, 16, 64, 256\}$
on an A100-SXM4-80GB node (Intel Xeon Platinum~8468, top row) versus our primary H100-80GB node
(AMD EPYC~7R13, bottom row).}
\label{fig:supp-a100-e2e}
\vspace{-4pt}
\end{figure*}

\begin{figure}[!t]
\centering
\includegraphics[width=\columnwidth]{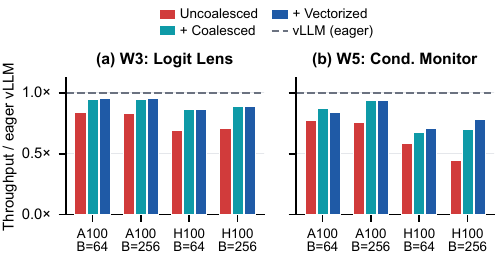}\par
\setlength{\abovecaptionskip}{4pt}
\caption{Eager-engine coalescing and vectorization ablation on Llama-3.1-8B (\tp$=1$, $B \in \{64, 256\}$)
across A100 and H100, normalized to unmodified eager \vllm throughput.}
\label{fig:supp-a100-coalesce}
\vspace{-4pt}
\end{figure}

\begin{table*}[!t]
\caption{Multi-GPU Llama-3.1-70B (\tp$=4$) cross-platform wall-clock latencies (seconds) and
throughput ratios (relative to compiled \vllm~0.33.0) across $4\times$A100-80GB (Xeon~8468) and
$4\times$H100-80GB (EPYC~7R13), paired with direct single-step eager decode host-dispatch
(\texttt{sent}) vs.\ GPU-completion (\texttt{done}) timings (ms) on Llama-3.1-8B.}
\label{tab:supp-a100}
\centering
\footnotesize
\setlength{\tabcolsep}{2.4pt}
\renewcommand{\arraystretch}{1.09}
\begin{tabular}{@{}llrrrrrrrr@{}}
\toprule
& & \multicolumn{4}{c}{\textbf{$4\times$A100-80GB (Xeon~8468)}} & \multicolumn{4}{c}{\textbf{$4\times$H100-80GB (EPYC~7R13)}} \\
\cmidrule(lr){3-6} \cmidrule(lr){7-10}
\textbf{Workload} & \textbf{System}
  & \textbf{$B{=}1$} & \textbf{$B{=}16$} & \textbf{$B{=}64$} & \textbf{$B{=}256$}
  & \textbf{$B{=}1$} & \textbf{$B{=}16$} & \textbf{$B{=}64$} & \textbf{$B{=}256$} \\
\midrule
70B W1 & \vllm (s) & 29.34 & 38.96 & 15.56 & 10.88 & 16.16 & 20.14 & 7.54 & 4.56 \\
  & \sys taps & 29.4s (1.00$\times$) & 41.1s (0.95$\times$) & 16.1s (0.96$\times$) & 11.0s (0.99$\times$) & 18.5s (0.88$\times$) & 22.3s (0.90$\times$) & 7.90s (0.95$\times$) & 4.64s (0.98$\times$) \\
  & \sys dyn. & 45.9s (0.64$\times$) & 58.4s (0.67$\times$) & 21.7s (0.72$\times$) & 13.2s (0.82$\times$) & 80.3s (0.20$\times$) & 88.2s (0.23$\times$) & 27.3s (0.28$\times$) & 12.3s (0.37$\times$) \\
  & \vllm eager & 32.6s (0.90$\times$) & 42.0s (0.93$\times$) & 16.4s (0.95$\times$) & 11.1s (0.98$\times$) & -- & -- & -- & -- \\
\midrule
70B W5 & \vllm (s) & 29.34 & 38.95 & 15.57 & 10.91 & 16.18 & 20.14 & 7.54 & 4.59 \\
  & \sys taps & 30.9s (0.95$\times$) & 42.5s (0.92$\times$) & 16.5s (0.94$\times$) & 11.2s (0.97$\times$) & 21.2s (0.76$\times$) & 24.9s (0.81$\times$) & 8.66s (0.87$\times$) & 4.87s (0.94$\times$) \\
  & \sys dyn. & 46.3s (0.63$\times$) & 58.9s (0.66$\times$) & 22.5s (0.69$\times$) & 14.7s (0.74$\times$) & 80.1s (0.20$\times$) & 88.9s (0.23$\times$) & 28.5s (0.26$\times$) & 13.3s (0.34$\times$) \\
  & \vllm eager & 32.7s (0.90$\times$) & 42.0s (0.93$\times$) & 16.4s (0.95$\times$) & 11.1s (0.98$\times$) & -- & -- & 18.2s (0.41$\times$) & -- \\
\midrule
70B W3 & \vllm (s) & 0.91 & 7.93 & 6.95 & 6.70 & 0.46 & 3.39 & 3.01 & 2.89 \\
  & \sys taps & 1.11s (0.82$\times$) & 8.47s (0.94$\times$) & 7.36s (0.94$\times$) & 7.08s (0.95$\times$) & 1.02s (0.45$\times$) & 4.21s (0.80$\times$) & 3.26s (0.92$\times$) & 3.08s (0.94$\times$) \\
  & \sys dyn. & 1.62s (0.56$\times$) & 10.6s (0.75$\times$) & 8.94s (0.78$\times$) & 8.85s (0.76$\times$) & 1.99s (0.23$\times$) & 7.06s (0.48$\times$) & 4.80s (0.63$\times$) & 4.88s (0.59$\times$) \\
  & \vllm eager & 0.93s (0.98$\times$) & 7.91s (1.00$\times$) & 6.98s (1.00$\times$) & 6.74s (0.99$\times$) & -- & -- & 3.10s (0.97$\times$) & -- \\
\midrule
8B Step & \texttt{sent}/\texttt{done} (ms)
  & 13.7 / 15.6 & 13.6 / 18.1 & 13.6 / 21.0 & 13.5 / 46.3
  & 63.9 / 64.2 & 65.8 / 66.1 & 65.6 / 66.0 & 65.7 / 66.1 \\
\bottomrule
\end{tabular}
\vspace{-4pt}
\end{table*}

\paragraph{Setup and invariant system ordering.}
To isolate how CPU-to-GPU speed ratios affect white-box mediation, we replicate our offline
evaluation on a second machine with slower GPUs and faster single-thread host dispatch:
A100-SXM4-80GB GPUs paired with an Intel Xeon Platinum~8468 CPU (Apptainer~1.4.5), running the
identical benchmark commit, prompt traces, and container package files as our primary H100-80GB node
(AMD EPYC~7R13, Docker).
Every timed run on both platforms passes output-parity verification.
Across all workloads, batch sizes $B \in \{1, 16, 64, 256\}$, and model sizes (8B in
\Cref{fig:supp-a100-e2e} and 70B \tp$=4$ in \Cref{tab:supp-a100}), system ordering is invariant:
compiled \vllm $\ge$ \sys (taps) $>$ \sys (dynamic) $>$ \vllmlens on decode workloads (W1, W5), and
compiled \vllm $\ge$ \sys (taps) $>$ \vllmlens $>$ \sys (dynamic) on 32/80-layer prefill logit lens
(W3).

\paragraph{GPU-bound vs.\ host-bound execution.}
Relative white-box overhead is uniformly smaller on A100 than on H100: at $B=256$, \sys (taps)
retains $95$--$98\%$ of compiled \vllm throughput on 8B ($4{,}237$ vs.\ $4{,}169$\,ms on W1;
$4{,}360$ vs.\ $4{,}175$\,ms on W5; $2{,}611$ vs.\ $2{,}482$\,ms on W3) and $94$--$99\%$ on 70B
(\Cref{tab:supp-a100}), compared to $78$--$89\%$ on 8B and $94$--$98\%$ on 70B on H100.
Similarly, unmodified eager \vllm loses only $1$--$6\%$ on 8B ($2$--$10\%$ on 70B) on A100, whereas
on H100 it loses $31$--$69\%$ on 8B decode ($59\%$ at $B=64$ on 70B W5).
The bottom row of \Cref{tab:supp-a100} directly measures why via an isolated eager decode step
microbenchmark on Llama-3.1-8B ($5.70\,\mu$s vs.\ $6.37\,\mu$s per tiny CUDA launch): on the
A100+Xeon node, the host finishes issuing all step kernels (\texttt{sent}: $13.5$--$13.7$\,ms,
independent of $B$) before the A100 finishes executing them (\texttt{done}: $15.6 \to 46.3$\,ms as
$B$ grows), keeping execution GPU-bound.
On the H100+EPYC node, faster H100 kernels complete immediately behind host dispatch (\texttt{sent}
$\approx$ \texttt{done} at $64$--$66$\,ms), exposing every per-step Python launch on the critical
path.
Consequently, upgrading from A100 to H100 accelerates compiled \vllm by $1.7\times$--$2.5\times$ and
\sys (taps) by $2.0\times$--$2.4\times$ at $B=256$ across 8B and 70B, whereas host-bound
configurations take comparable or longer wall-clock time on the H100 node (for example, 8B W1
\vllmlens at $B=256$ runs in $18{,}130$\,ms on H100 vs.\ $19{,}435$\,ms on A100, a $1.07\times$
gain, and $B=1$ eager \vllm takes $21{,}096$\,ms on H100 vs.\ $11{,}930$\,ms on A100).

\paragraph{Coalescing and vectorization across platforms.}
\Cref{fig:supp-a100-coalesce} confirms that site-level coalescing and template vectorization improve
throughput in the same direction on both machines, with larger gains where host dispatch dominates:
on 8B W5 at $B=256$, moving from uncoalesced coroutines to vectorization lifts throughput by
$1.24\times$ on A100 ($5{,}578 \to 4{,}485$\,ms, reaching $94\%$ of eager \vllm) and by $1.76\times$
on H100 ($5{,}591 \to 3{,}175$\,ms), while at $B=64$ on A100 coalesced coroutines slightly lead
branchless vectorization ($7{,}830$ vs.\ $8{,}142$\,ms) before vectorization crosses ahead at
$B=256$ ($4{,}485$ vs.\ $4{,}514$\,ms) for the same reason seen in Figure~7c of the main paper.

\section{Kernel, Distributed, and Runtime Tables}
\label{sec:supp-kernels}

\begin{table*}[!t]
\caption{Five-kernel numerical fidelity (against exact \texttt{float32} formulas on captured
in-flight kernel inputs), idle shim decode TPOT at $B=64$ under piecewise CUDA graphs, and active
single-layer slice-reconstruction forward latencies on H100.}
\label{tab:supp-kernels}
\centering
\footnotesize
\setlength{\tabcolsep}{2.6pt}
\renewcommand{\arraystretch}{1.11}
\begin{tabular}{@{}llllrrrrr@{}}
\toprule
& & & \multicolumn{2}{c}{\textbf{Slice Fidelity}} & \multicolumn{2}{c}{\textbf{Idle TPOT ($B=64$)}} & \multicolumn{2}{c}{\textbf{Active Slice (ms)}} \\
\cmidrule(lr){4-5} \cmidrule(lr){6-7} \cmidrule(lr){8-9}
\textbf{Kernel} & \textbf{Model (\tp)} & \textbf{Queried Virtual Site \& Slice}
  & \textbf{Min Cos.} & \textbf{Max Rel.\ $\ell_2$}
  & \textbf{\sys{} / \vllm} & \textbf{vs.\ Eager}
  & \textbf{Base} & \textbf{Active ($\Delta$)} \\
\midrule
FA3 & Llama-3.1-8B (1) & \texttt{attn.probs}, 1 head $\times$ 16 keys (2K) & $>0.999999$ & $5.6 \times 10^{-7}$ & $7.49 / 7.21$\,ms & $2.80\times$ & 51.1 & $52.6$ ($+1.5$) \\
FA3 & Llama-3.1-8B (1) & \texttt{attn.probs}, all 32 heads $\times$ 16K keys & $>0.999999$ & $4.3 \times 10^{-7}$ & $7.49 / 7.21$\,ms & $2.80\times$ & 483.8 & $487.5$ ($+3.7$) \\
FA2 / MLA & DeepSeek-V2-Lite (1) & \texttt{attn.probs}, expanded prefill (2K) & $>0.999999$ & $4.0 \times 10^{-6}$ & $9.18 / 6.61$\,ms & $4.56\times$ & 49.2 & $59.0$ ($+9.9$) \\
FA2 / MLA & DeepSeek-V2-Lite (1) & \texttt{attn.probs}, absorbed latent decode & $>0.999999$ & $3.2 \times 10^{-6}$ & $9.18 / 6.61$\,ms & $4.56\times$ & $10.8$/st & $13.5$ ($+2.7$/st) \\
GDN & Qwen3.5-35B-A3B (2) & Recurrent chunk boundary $h_c$ (1K) & $0.999994$ & $3.8 \times 10^{-3}$ & $11.25 / 6.85$\,ms & $7.75\times$ & 108.0 & $121.3$ ($+13.3$) \\
GDN & Qwen3.5-35B-A3B (2) & Interior offset $h_t$ (\texttt{float32} replay) & $0.999994$ & $3.4 \times 10^{-3}$ & $11.25 / 6.85$\,ms & $7.75\times$ & 108.0 & $126.0$ ($+18.0$) \\
Mamba-2 & Nemotron-3-30B (2) & SSM chunk boundary $h_c$ (1K) & $0.999999$ & $1.7 \times 10^{-3}$ & $10.93 / 7.31$\,ms & $4.48\times$ & 62.0 & $68.2$ ($+6.3$) \\
Mamba-2 & Nemotron-3-30B (2) & Interior offset $h_t$ (\texttt{float32} replay) & $0.999999$ & $1.6 \times 10^{-3}$ & $10.93 / 7.31$\,ms & $4.48\times$ & 62.0 & $71.3$ ($+9.4$) \\
Fused MoE & Qwen3.5-35B-A3B (2) & Unscaled \texttt{expert\_output} $[2048]$ (1K) & $0.999993$ & $3.7 \times 10^{-3}$ & $11.25 / 6.85$\,ms & $7.75\times$ & 108.0 & $140.9$ ($+32.9$) \\
\bottomrule
\end{tabular}
\vspace{-4pt}
\end{table*}

\begin{table*}[!t]
\caption{Summary of distributed (\S7.4) and runtime preservation (\S7.6) verification benchmarks.}
\label{tab:supp-inline-checks}
\centering
\footnotesize
\setlength{\tabcolsep}{3.8pt}
\renewcommand{\arraystretch}{1.09}
\begin{tabular}{@{}llp{5.55cm}p{5.55cm}@{}}
\toprule
\textbf{Subsystem Check} & \textbf{Configuration} & \textbf{Measured Performance / Overhead} & \textbf{Correctness \& Parity Verification} \\
\midrule
\tp$=4$ sharded gather & Llama-3.1-70B, $B=64$ & Idle taps: $+0.2$--$0.7\%$ ($700.3$\,ms prefill, $1{,}838$\,ms decode); full 4-rank QKV ($d{=}10{,}240$) \& MLP ($d{=}28{,}672$) assembly: $+1.1$--$1.5\%$ prefill, $+5.5$--$5.9\%$ decode & $100\%$ same-mode token parity vs.\ piecewise \vllm; zero extra NCCL collectives on unhooked modules. \\
\tp$=8$ decode scaling & Llama-3.1-70B, $B=64$ & W1: $1{,}634.4$\,ms vs.\ $1{,}237.6$\,ms stock ($0.76\times$); W5: $1{,}746.8$\,ms vs.\ $1{,}241.7$\,ms stock ($0.71\times$) & Verified steered shifts and probe readouts across all 8 ranks. \\
Compiled \ep$=2, 4, 8$ & Qwen3.5-35B-A3B, $B=16$ & All-layer logit lens: $287.0$\,ms (\ep$=2$, $0.78\times$), $292.0$\,ms (\ep$=4$, $0.80\times$), $316.9$\,ms (\ep$=8$, $0.85\times$) & Cross-rank agreement on routed-expert slices; zero extra collectives on unhooked MoE blocks. \\
Cross-\pp cond.\ writes & Llama-3.1-70B, \pp$=2, 4$ & Unvectorized \texttt{L10 $\to$ L50} Python \texttt{if} branch + \texttt{L79} readout across \pp$=2\times$\tp$=2$ and \pp$=4\times$\tp$=1$ & $100\%$ branch-decision \& top-1 logit match vs.\ \pp$=1\times$\tp$=4$ ($0.99999$ L50 cosine, softmax TV $\le 0.011$). \\
Salted prefix caching & Llama-3.1-8B, 2K prefix & Warm TTFT: $14.1$\,ms unhooked ($3.98\times$ vs.\ $56.2$\,ms cold), $14.6$\,ms same-template ($3.94\times$); ad-hoc trace: $55.9$\,ms fresh prefill & Cuts cross-request KV cache pollution on co-scheduled unhooked traffic from $100\%$ (unsalted) to $0\%$ (salted). \\
On-demand AST hooks & Llama-3.1-8B, dynamic & One-time AST rewrite + install: $1.7 + 4.7$\,ms ($+3.0$\,ms first-request excess); uninstrumented TPOT: $22.85 \to 23.02$\,ms ($+0.75\%$) & Cached per module class; zero overhead on unrewritten modules. \\
Forced KV preemption & Llama-3.1-8B, 133 KV blks & 4 contenders ($512$\,tok) force scheduler eviction \& recomputation in taps ($601 \to 1{,}108$\,ms) and eager ($1{,}822 \to 3{,}279$\,ms) & $100\%$ token parity vs.\ uncontended execution; $64/64$ step-aligned saves preserved via coroutine visit counters. \\
\bottomrule
\end{tabular}
\vspace{-4pt}
\end{table*}

\paragraph{Five-kernel fidelity and active reconstruction cost.}
\Cref{tab:supp-kernels} details every kernel measurement summarized in \S7.5.
First, \texttt{float32}-accumulated attention normalizers (\texttt{lse} in FA3 and MLA) match exact
\texttt{float32} reference probabilities to $\le 4.0 \times 10^{-6}$ relative $\ell_2$ error, while
\texttt{bfloat16}-checkpointed recurrent and MoE kernels (GDN, Mamba-2, Fused MoE) match within one
\texttt{bfloat16} ULP ($1.6$--$3.8 \times 10^{-3}$ relative $\ell_2$, $>0.99999$ cosine similarity),
avoiding the $44.9\%$ relative $\ell_2$ routing drift caused by eager \texttt{bfloat16} attention on
DeepSeek-V2-Lite.
Second, when taps are declared but unqueried ($B=64$), idle shims add $3.8\%$ decode TPOT on dense
FA3 ($7.49$ vs.\ $7.21$\,ms) and keep hybrid MLA/SSM/MoE decode TPOT $4.48\times$--$7.75\times$
faster than forced-eager \vllm, while producing bitwise-identical forward outputs to same-mode
unmodified \vllm across all five models.
Third, active slice reconstruction scales with the queried coordinates rather than the full
unmaterialized state: even reconstructing an entire $32\text{-head} \times 16\text{K-key}$ attention
row on FA3 adds $+3.7$\,ms ($+0.8\%$ over $483.8$\,ms), absorbed-latent MLA decode adds
$+2.7$\,ms/step without expanding the paged latent KV cache, single-chunk recurrent replay adds
$+6.3$--$18.0$\,ms, and Fused MoE workspace slicing adds $+32.9$\,ms while preserving $100\%$
same-mode token parity on deferred-reduction \texttt{MoERunner} outputs.

\paragraph{Distributed shards, cross-stage writes, and runtime isolation.}
\Cref{tab:supp-inline-checks} consolidates the seven distributed and runtime checks from
\S\S7.4 and~7.6.
Under \tp and \ep, assembling sharded QKV outputs, MLP down-projection inputs, or routed-expert
slices incurs collectives only at hooked modules while leaving unhooked layers untouched, explaining
the $1.1$--$5.9\%$ assembly overhead at \tp$=4$ and the rising $0.78\times \to 0.85\times$ efficiency
from \ep$=2$ to \ep$=8$.
Under \pp, replicating the full coroutine over local modules and relayed read slices ensures every
stage evaluates identical Python branches without mid-step RPCs, matching single-stage post-edit
activations ($0.99999$ cosine) and greedy predictions ($100\%$ top-1).
Finally, contract-salted KV block hashes isolate cached prefixes across policies ($0\%$ pollution at
$3.94\times$--$3.98\times$ warm TTFT speedup), per-module AST caching bounds uninstrumented dynamic
overhead below $1\%$, and coroutine visit counters keep stateless interventions step-aligned across
forced KV eviction and recomputation.

\FloatBarrier
\end{document}